%% file: main.tex
\documentclass[11pt]{article}

\usepackage[preprint]{acl}

\usepackage{times}
\usepackage{latexsym}
\usepackage[T1]{fontenc}
\usepackage[utf8]{inputenc}
\usepackage{iftex}
\ifPDFTeX
  \usepackage[protrusion=true,expansion=true,stretch=20,shrink=20]{microtype}
\else
  \usepackage[protrusion=true,expansion=false]{microtype}
\fi
\usepackage{inconsolata}
\usepackage[htt]{hyphenat}
\newcommand{\hy}{-\hspace{0pt}}
\usepackage{amsmath,amssymb,amsthm}
\usepackage{booktabs}
\usepackage{graphicx}
\usepackage{multirow}
\usepackage{array}
\usepackage{colortbl}
\usepackage{xcolor}
\usepackage{enumitem}
\setlist{parsep=0pt,partopsep=0pt}

\newtheorem{proposition}{Proposition}

\definecolor{hlbg}{RGB}{238,247,246}
\definecolor{subbg}{RGB}{241,245,249}

\newcommand{\SC}{\mathrm{SC}}
\newcommand{\SCtilde}{\widetilde{\mathrm{SC}}}
\newcommand{\Hbind}{H_{\mathrm{bind}}}
\newcommand{\logit}{\mathrm{logit}}
\newcommand{\clip}{\mathrm{clip}}
\newcommand{\ind}{\mathbb{I}}

\title{Diagnosing and Mitigating Cross-Entity Binding Errors through Attention Head Interventions}

\author{
  Yibo Liu$^{1}$ \quad Guolong Zheng$^{1}$ \quad Huizhen Huang$^{1}$ \\
  \bfseries Xu Yang$^{2}$ \quad Chen Hou$^{1}$ \quad Tao Huang$^{1}$ \\[4pt]
  $^{1}$School of Computer and Big Data, Minjiang University \\
  $^{2}$School of Computer and Security Engineering, Minjiang University
}

\begin{document}
\maketitle

\begin{abstract}
Large language models can faithfully reproduce information from a context yet attribute it to the wrong entity. This raises a fundamental question about how models associate retrieved information with the entities it describes. We investigate this phenomenon by measuring attention competition between the queried entity and other entities in the context. We identify a sparse subset of attention heads, which we call \emph{Binding Heads}, whose attention patterns reliably predict cross-entity attribution errors. Across seven models, these heads partially overlap with retrieval heads but exhibit systematic differences in layer depth and functional behavior. In five models, counterfactual activation patching of the top 15\% of heads changes 64.7\% of initially correct answers to the exact counterfactual answer, compared with 17.1\% for layer-matched random heads. Building on these findings, we introduce Binding Conflict-Aware Steering (BCAS), an inference-time intervention that selectively redirects attention toward the queried entity. Across 13 models, BCAS reduces the average entity swap rate from 15.0\% to 0.9\% on controlled extraction tasks. Heads identified using only 30 short English documents also transfer across context lengths, input formats, and languages. At 32K tokens, steering these heads improves average extraction accuracy from 74.4\% to 97.6\% across six models.
\end{abstract}

\input{sections/01_intro}
\input{sections/02_method}
\input{sections/03_setup}
\input{sections/04_results}
\input{sections/05_related_conclusion}

\input{sections/06_limitations_ethics}

\bibliography{custom}

\clearpage
\appendix
\input{sections/appendix}

\end{document}

%% file: sections/01_intro.tex
\section{Introduction}
\label{sec:intro}

\begin{figure*}[t]
\centering
\includegraphics[width=0.80\textwidth]{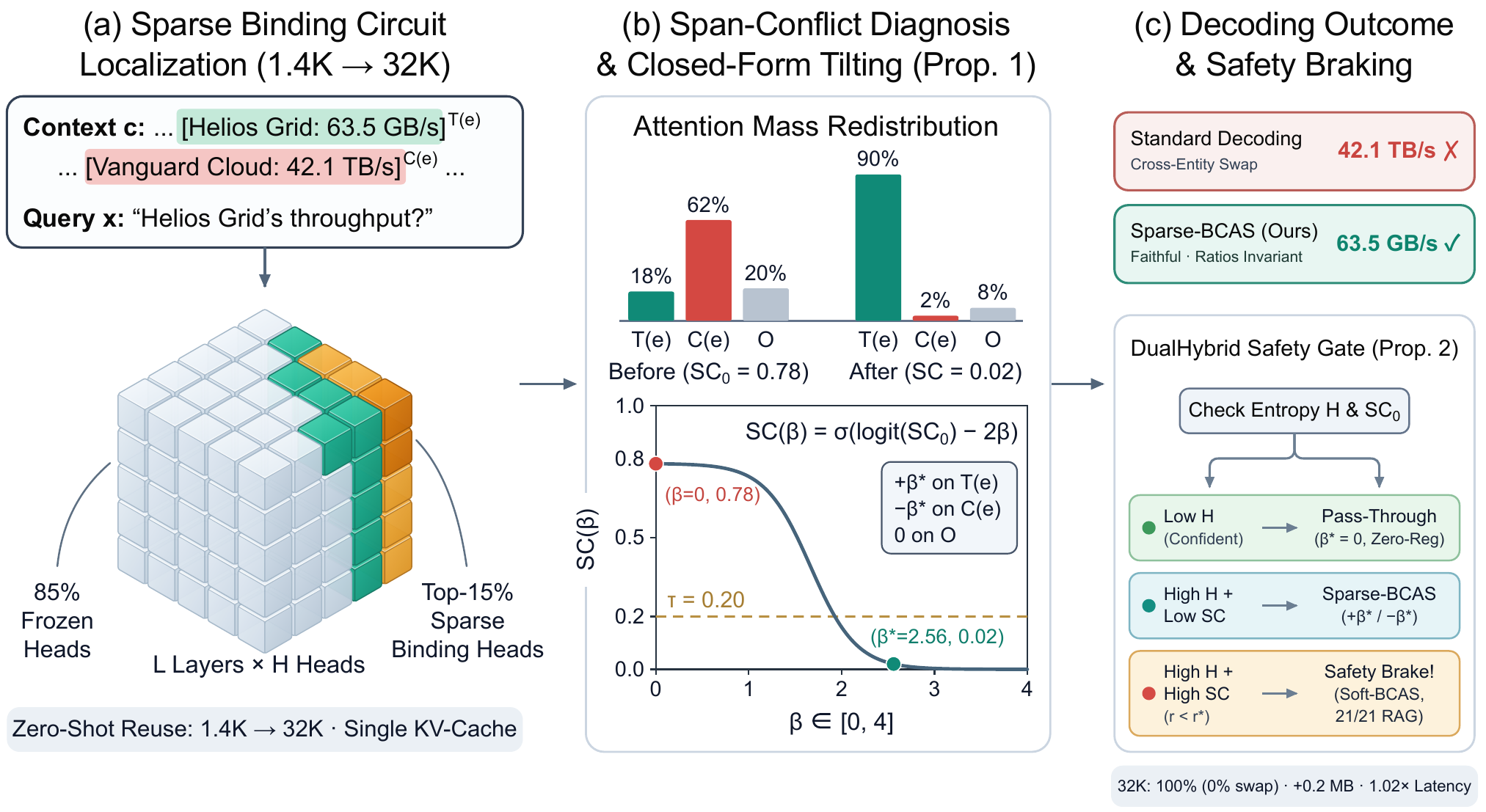}
\caption{\textbf{Diagnosing and correcting cross-entity swaps.}
\textbf{(a)}~We reuse the top 15\% of heads selected on 30 English documents (1.4K tokens each) in 32K contexts, Agent JSON, and Chinese briefings.
\textbf{(b)}~Let $M_T$ and $M_C$ denote attention mass on target and competing spans. In a single head, biases $(+\beta,-\beta,0)$ on target, competing, and neutral tokens multiply $M_C/M_T$ by $e^{-2\beta}$ while preserving within-span ratios. For initial conflict $\SC_0=M_C/(M_T+M_C)$ above the trigger ($\tau_{\mathrm{trig}}=0.20$), the minimum bias for a feasible target $\tau_{\mathrm{target}}$ is $\beta^*=\tfrac{1}{2}[\logit(\SC_0)-\logit(\tau_{\mathrm{target}})]$ (Prop.~\ref{prop:tilting}). With $\tau_{\mathrm{target}}=0.02$, $\beta^*\approx 2.56$ reduces conflict from 0.775 to 0.02 and raises target attention from 18\% to 90\%.
\textbf{(c)}~In the 32K \texttt{Mistral-7B} example, Sparse-BCAS corrects the throughput swap (42.1\,TB/s $\to$ 63.5\,GB/s). In dense retrieval, DualHybrid with AttnRecovery outperforms Always-Rebind in all 21 model--dataset pairs.}
\label{fig:overview}
\end{figure*}

Large language models (LLMs) are increasingly used to synthesize information about multiple entities, whether in long documents \citep{liu2024lost,hsieh2024ruler}, concurrent tool responses from autonomous agents, or retrieved passages in retrieval-augmented generation (RAG) \citep{yang2018hotpotqa,ho2020constructing,trivedi2022musique}. In these settings, finding the right information is only part of the task. The model must also associate each piece of information with the entity it describes. For example, when a document reports a throughput of 63.5 GB/s for Helios Grid and 42.1 TB/s for Vanguard Cloud, a model asked about Helios Grid may instead return 42.1 TB/s (Figure~\ref{fig:overview}). The value itself is present in the context, but its association with the queried entity is incorrect. We term this failure \emph{Intra-Context Cross-Entity Binding Interference} (ICBI).

ICBI differs from hallucinations unsupported by the context. Methods measuring overall context reliance may miss whether the retrieved information belongs to the right entity. Lookback Lens \citep{chuang2024lookback} contrasts context vs.\ generated attention without separating competing entities; CAD \citep{shi2024trusting} amplifies context generally and can reinforce competitors; DoLa \citep{chuang2024dola} contrasts layers without entity disambiguation. Attention steering methods such as PASTA \citep{zhang2024pasta} and SpotLight \citep{venkateswaran2025spotlight} act more directly, yet suppressing non-target tokens can weaken useful evidence or instructions when target spans are misaligned. This motivates a selective approach separating target, competing, and neutral spans (structured comparison in Appendix Table~\ref{tab:related}).

Prior work studied in-context entity binding \citep{feng2024binding} and Retrieval Heads \citep{wu2025retrieval}. We ask whether a sparse head subset diagnoses and controls cross-entity binding errors. Using \emph{Span-Conflict}---the share of attention on competing vs.\ target-plus-competing spans---we identify \emph{Sparse Binding Heads} (Binding Heads for short). Across seven models, binding\hy unique heads sit deeper than Retrieval\hy only heads, with shared heads in between. Crucially, heads calibrated from just 30 short 1.4K English documents transfer zero-shot across context lengths, formats, and Chinese without re-selection.

Building on this finding, we introduce \emph{Binding Conflict-Aware Steering} (BCAS), an inference-time framework that intervenes only on Sparse Binding Heads. It increases attention toward the target entity and reduces attention toward competing entities while leaving the attention logits of neutral tokens unchanged. We show that this intervention reduces the competitor-to-target attention ratio exponentially while preserving relative attention weights within each span, yielding a closed-form expression for the steering strength (Proposition~\ref{prop:tilting}). The framework operates with a single KV cache and extends to free-form generation by updating entity spans as generation proceeds.

A further insight emerges when the retrieval process is imperfect. High attention conflict may indicate not only an incorrect binding but also that the model is attending to relevant evidence outside the selected target span. Suppressing competing spans in this case can interfere with the model's ability to recover the correct answer. Our theoretical analysis relates this risk to retriever recall (Proposition~\ref{prop:trap}), motivating DualHybrid, an adaptive strategy that combines attention conflict with prediction uncertainty to determine when stronger intervention is appropriate.

We evaluate our framework across 13 open-weight LLMs from five families (0.5B--14.8B). Our contributions are threefold:
\begin{itemize}[leftmargin=1.1em,itemsep=1.2pt,topsep=2pt]
\item \textbf{Sparse, transferable binding circuit.} In all seven models examined, binding-only heads lie deeper on average than retrieval-only heads. Across 11 models (0.5B--8B), Span-Conflict in the top 5\% of heads distinguishes swaps from correct answers with AUROC ranging from 0.946 to 0.999. We test 120 counterfactual pairs across five models. Patching the top 15\% of heads changes \textbf{64.7\%} of initially correct answers (381/589) to the exact counterfactual answer, compared with \textbf{17.1\%} for layer-matched random heads and 0\% for the bottom 15\% (Figure~\ref{fig:causal_main}).
    \item \textbf{Targeted intervention.} Steering the top 15\% of heads reduces the mean swap rate from 15.0\% to 0.9\% across 13 models. At 32K tokens, reusing the heads selected on 1.4K-token documents raises mean accuracy from 74.4\% to 97.6\% across six models with fixed steering strength.
    \item \textbf{When to steer.} We derive the minimum bias needed to meet a feasible conflict threshold in a single head and use it to guide adaptive steering. Under noisy retrieval, high conflict can signal missed evidence. A separately calibrated routing strategy outperforms unconditional rebinding in all 21 dense-retrieval settings.
\end{itemize}

%% file: sections/02_method.tex
\section{Method and Theoretical Analysis}
\label{sec:method}

\subsection{Zero-Oracle Span Alignment}
\label{sec:alignment}
Consider an autoregressive LLM ($L$ layers, $H$ heads) decoding step $t$ given context $c$ and query $x$ referencing entity $e_t$. Under a strict \textbf{zero-oracle protocol}---never inspecting gold answers or supporting labels---a domain-general aligner partitions $\{1,\dots,t\} = T(e_t) \sqcup C(e_t) \sqcup O(e_t)$ into \emph{Target Span} $T(e_t)$, \emph{Competitor Spans} $C(e_t)$, and \emph{Neutral Tokens} $O(e_t)$ (instructions, query, fillers, generated tokens) without rigid templates: JSON key parsing splits concurrent tool logs by \texttt{record\_id}; regex/NER partitions template-free prose and streaming summaries; and lexical (BM25; \citealp{robertson2009bm25}) or dense (\texttt{all-MiniLM-L6-v2}; \citealp{reimers2019sentencebert}) Top-$K$ retrievers partition open-domain multi-document RAG passages.

\subsection{Span-Conflict and Head Calibration}
\label{sec:premise}
At decode step $t$ ($q_{\text{len}}=1$), head $(\ell,h)$ computes pre-softmax logits $s_t^{(\ell,h)} \in \mathbb{R}^t$ and native attention weights $A_t^{(\ell,h)} = \mathrm{softmax}(s_t^{(\ell,h)})$. Defining the target and competitor span attention masses $M_T = \sum_{j \in T(e_t)} A_{t,j}^{(\ell,h)}$, $M_C = \sum_{j \in C(e_t)} A_{t,j}^{(\ell,h)}$, and $M_O = \sum_{j \in O(e_t)} A_{t,j}^{(\ell,h)}$ (so $M_T+M_C+M_O=1$), we define \textbf{Span-Conflict} ($\SC$) as the competitor share of the target-vs-competitor attention tug-of-war:
\begin{equation}
\SC_t^{(\ell,h)} = \frac{M_C}{M_T + M_C + \varepsilon},
\label{eq:sc}
\end{equation}
with numerical stabilizer $\varepsilon=10^{-12}$. For any head subset $S$, $\SC_t(S) = \frac{1}{|S|}\sum_{(\ell,h)\in S}\SC_t^{(\ell,h)}$.

\paragraph{Zero-Training 1.4K Offline Calibration.}
On a disjoint calibration split $D_{\mathrm{cal}}$ of 30 short 1.4K English briefings (90 slots; binary $y_i\in\{0,1\}$ marking any incorrect native output), greedy decoding ranks every head $(\ell,h)$ by Mann--Whitney $U$ AUROC \citep{mann1947test} separating errors ($D_{\mathrm{cal}}^+$) from faithful outputs ($D_{\mathrm{cal}}^-$), while test AUROC compares swaps with correct outputs through 8B and with all non-swaps at 14.8B (Table~\ref{tab:expA}). For distinct positive and negative scores, the calibration statistic is
\begin{equation}
\begin{aligned}
\mathrm{AUROC}(\ell,h) = &\frac{1}{|D_{\mathrm{cal}}^+|\,|D_{\mathrm{cal}}^-|} \sum_{i\in D_{\mathrm{cal}}^+}\sum_{k\in D_{\mathrm{cal}}^-} \\
&\ind\!\left[\SC_i^{(\ell,h)} > \SC_k^{(\ell,h)}\right].
\end{aligned}
\label{eq:auroc}
\end{equation}
We use the Top\hy 5\% heads for swap diagnosis (capped at Top\hy 20 archived heads in downstream adaptive scripts) and the full Top\hy 15\% as $\Hbind$ (Appendix~\ref{app:algo}, Algorithm~1, Figure~\ref{fig:supp_circuits}). The remaining 85\% stay untouched, and $\Hbind$ transfers \emph{zero-shot} across 32K, JSON, prose, and Chinese without retuning.

\subsection{Single-KV-Cache Ternary Steering}
\label{sec:steering}
At every decode step ($q_{\text{len}}=1$), \textbf{Sparse-BCAS} injects a lightweight 1D ternary pre-softmax bias vector $b(\beta_t)\in\mathbb{R}^t$---setting $b_j(\beta_t)=+\beta_t$ for $j\in T(e_t)$, $-\beta_t$ for $j\in C(e_t)$, and $0$ for $j\in O(e_t)$---exclusively into heads $(\ell,h)\in\Hbind$ directly inside fused PyTorch Scaled Dot-Product Attention (SDPA; \citealp{dao2022flashattention}):
\begin{equation}
\begin{aligned}
\tilde{A}_t^{(\ell,h)}(\beta_t) &= \mathrm{softmax}\!\Big(q_t K_{1:t}^\top / \sqrt{d_k} \\
&\quad + M_t^{\mathrm{causal}} + \ind_{(\ell,h)\in\Hbind}\,b(\beta_t)\Big).
\end{aligned}
\label{eq:sdpa}
\end{equation}
Crucially, because $b(\beta_t)$ acts strictly on single-query decode logits ($q_{\text{len}}=1$) without modifying cached key/value tensors $K_{1:t}, V_{1:t}$, Sparse-BCAS achieves exact \textbf{Single-KV-Cache reuse}: combined with 2,048-token chunked prefill and \texttt{logits\_to\_keep=1}, the KV cache and bias vector grow linearly with context length at fixed model size. In free-form multi-entity generation, \textbf{Dynamic-BCAS} detects entity transitions online from emitted tokens and swaps only the 1D mask $b(\beta_t)$ in place---never reloading or recomputing the KV cache.

\subsection{Formal Theoretical Propositions}
\label{sec:theory}
We now state two formal propositions governing Sparse-BCAS in clean contexts and unbraked steering under noisy retrieval; complete five-step proofs of both propositions are provided in Appendix~\ref{app:proofs}.

\begin{proposition}[Exponential Odds Tilting, Intra-Span Invariance, and Closed-Form $\beta_t^*$ in Sparse-BCAS]
\label{prop:tilting}
\textbf{Assumptions.} For a single attention head $(\ell,h)$ with fixed pre-softmax logits $s_t^{(\ell,h)}$ under Secs.~\ref{sec:premise}--\ref{sec:steering}, $M_T, M_C > 0$, and $\SC_0 = M_C/(M_T+M_C) \in (0,1)$ ($\varepsilon\to 0$), let $\tilde{A}_t(\beta)$ follow Eq.~(\ref{eq:sdpa}) for $\beta \ge 0$ and $\SCtilde(\beta) = \tilde{M}_C(\beta)/(\tilde{M}_T(\beta)+\tilde{M}_C(\beta))$.

\textbf{Claims.} For every $\beta \ge 0$:
\begin{enumerate}[label=(\roman*),leftmargin=1.35em,itemsep=1pt,topsep=1.5pt]
    \item \emph{Exact Exponential Odds Tilting \& Strict Monotonicity:} $\tilde{A}_{t,j}(\beta) = A_{t,j} e^{b_j(\beta)}/Z(\beta)$ with $Z(\beta)=e^\beta M_T + e^{-\beta} M_C + M_O > 0$; $\SCtilde(\beta)$ is strictly decreasing ($\mathrm{d}\SCtilde/\mathrm{d}\beta = -2\SCtilde(1-\SCtilde) < 0$) and satisfies
    \begin{equation}
    \begin{aligned}
    \frac{\tilde{M}_C(\beta)}{\tilde{M}_T(\beta)} &= e^{-2\beta}\frac{M_C}{M_T} \\
    \Longleftrightarrow\quad \SCtilde(\beta) &= \sigma\!\big(\logit(\SC_0) - 2\beta\big).
    \end{aligned}
    \label{eq:odds}
    \end{equation}
    \item \emph{Intra\hy Span Ratio Invariance:} For any region $S\in\{T,C,O\}$ and any tokens $j_1,j_2\in S$ with $A_{t,j_2}>0$, $\tilde{A}_{t,j_1}(\beta)/\tilde{A}_{t,j_2}(\beta) = A_{t,j_1}/A_{t,j_2}$.
    \item \emph{Minimum Single-Head Bias for a Feasible Conflict Target:} Given $\tau_{\mathrm{trig}} \in (0,1)$, target cap $\tau_{\mathrm{target}} \in (0,\tau_{\mathrm{trig}}]$, and bound $\beta_{\max} > 0$, define $\beta_{\mathrm{raw}}^* = \tfrac{1}{2}[\logit(\SC_0)-\logit(\tau_{\mathrm{target}})]$. Whenever $\SC_0 > \tau_{\mathrm{trig}}$ and $\beta_{\mathrm{raw}}^* \le \beta_{\max}$, Eq.~(\ref{eq:betastar}) is the unique minimum strength attaining $\SCtilde(\beta) \le \tau_{\mathrm{target}}$; if $\beta_{\mathrm{raw}}^* > \beta_{\max}$, it equals $\beta_{\max}$ and uniquely minimizes $\SCtilde(\beta)$ on $[0,\beta_{\max}]$ (and gives $0$ when $\SC_0 \le \tau_{\mathrm{trig}}$):
    \begin{equation}
    \beta_t^* = \clip_{[0,\beta_{\max}]}(\beta_{\mathrm{raw}}^*)\cdot \ind[\SC_0 > \tau_{\mathrm{trig}}].
    \label{eq:betastar}
    \end{equation}
\end{enumerate}
\end{proposition}

For a single head with fixed logits, Proposition~\ref{prop:tilting} gives the minimum bias that meets a feasible conflict target once steering is triggered. For multi-head steering, we use the mean initial conflict across diagnostic heads in Eq.~(\ref{eq:betastar}) to estimate a shared bias for the selected binding heads. We use the same thresholds across models ($\tau_{\mathrm{trig}}=0.20$, $\tau_{\mathrm{target}}=0.02$, $\beta_{\max}=4.5$). The bias is zero at or below the trigger. The fixed-strength experiments instead use a bias selected on the calibration set.

\begin{proposition}[Inverse Selection Trap and Capability-Dependent Risk in Noisy RAG]
\label{prop:trap}
\textbf{Assumptions.} Let a zero-oracle retriever have recall $r = P(R=1) \in (0,1)$ ($R=1$: evidence in $T(e)$; $R=0$: miss, evidence in $C(e)$). On high-conflict triggers $H_{\SC} = \ind[\SC_0 > \tau_{\mathrm{trig}}]$ with rates $\alpha_{\mathrm{drift}} = P(H_{\SC}=1 \mid R=1) > 0$, $\gamma_{\mathrm{miss}} = P(H_{\SC}=1 \mid R=0) > 0$, and native accuracies conditional on a trigger and the indicated retrieval outcome $p_{m|1} \in [0,1)$, $p_{m|0} \in (0,1]$, let unbraked Hard-Rebind yield conditional hit gain $g \in (0, 1-p_{m|1}]$ and miss penalty $d \in (0, p_{m|0}]$ (with idealized Hard-Rebind attaining $g=1-p_{m|1}, d=p_{m|0}$).

\textbf{Claims.}
\begin{enumerate}[label=(\roman*),leftmargin=1.35em,itemsep=1pt,topsep=1.5pt]
    \item \emph{Critical Recall Boundary:} Unbraked Hard-Rebind strictly degrades conditional expected accuracy ($\Delta\mathrm{Acc}(H_{\SC}=1) < 0$) if and only if
    \begin{equation}
    \begin{aligned}
    r < r^* &= \frac{d\,\gamma_{\mathrm{miss}}}{d\,\gamma_{\mathrm{miss}} + g\,\alpha_{\mathrm{drift}}} \\
    &\xrightarrow{\text{ideal}} \frac{p_{m|0}\,\gamma_{\mathrm{miss}}}{p_{m|0}\,\gamma_{\mathrm{miss}} + (1-p_{m|1})\,\alpha_{\mathrm{drift}}}.
    \end{aligned}
    \label{eq:rstar}
    \end{equation}
    \item \emph{Capability\hy Dependent Risk \& Miss\hy Alarm Regime Shift:} Under the idealized model with $B=(1-p_{m|1})\alpha_{\mathrm{drift}} > 0$, $\partial r^*/\partial p_{m|0} = \gamma_{\mathrm{miss}} B / (p_{m|0}\gamma_{\mathrm{miss}}+B)^2 > 0$, so stronger self\hy rescuing LLMs (higher $p_{m|0}$) face a strictly higher risk threshold $r^*$; concurrently, whenever $\gamma_{\mathrm{miss}} > \alpha_{\mathrm{drift}}$, high $\SC_0$ strictly elevates the posterior miss probability $P(R=0\mid H_{\SC}=1) > 1-r$, acting as a zero\hy oracle retriever\hy miss alarm.
\end{enumerate}
\end{proposition}

\subsection{DualHybrid Three-Branch Safety Gate}
\label{sec:dualhybrid}
By Proposition~\ref{prop:trap}, hard rebinding reduces expected accuracy on triggered queries when $r<r^*$. To preserve evidence on potential misses, we use attention conflict and first-token entropy $H_0 = -\sum_{v\in V}p_0(v)\ln p_0(v)$ to route queries. In the sparse implementation, a single diagnostic probe on the final prompt token yields both scores after prefilling the preceding tokens. Fixed-strength Sparse-BCAS skips this probe. The \textbf{DualHybrid} rule uses thresholds $(\tau_H,\tau_{\mathrm{b}})$ (Algorithm~2 in Appendix~\ref{app:algo}).
\begin{equation}
\mathrm{Act} =
\begin{cases}
\text{Pass } (\beta^*=0), & H_0 \le \tau_H, \\
\text{Steer } (\pm\beta^*), & H_0 > \tau_H,\, \SC_0 \le \tau_{\mathrm{b}}, \\
\text{Brake (Soft)}, & H_0 > \tau_H,\, \SC_0 > \tau_{\mathrm{b}}.
\end{cases}
\label{eq:dualhybrid}
\end{equation}
In sparse decoding, we accept the probe's first prediction for confident queries ($H_0 \le \tau_H$) and continue without an extra forward pass. For uncertain queries, we remove only the probe token from the KV cache and reprocess it with fused SDPA under Sparse-BCAS or Soft-BCAS. Both branches reuse the cached prefix, never recomputing prefill. In multi-document QA, a separately calibrated gate uses mid-layer attention and first-token entropy to choose among the original, target-passage, and expanded-passage prompts (AttnRecovery).

%% file: sections/03_setup.tex
\section{Experimental Setup}
\label{sec:setup}

\paragraph{Models and Zero-Leakage Protocol.}
We evaluate 13 open-weight LLMs across 5 model families (0.5B--14.8B, 30$\times$ scale span): \texttt{Qwen2.5} (0.5B, 1.5B, 3B, 7B, 14B; \citealp{qwen2024qwen25}), \texttt{Qwen3} (0.6B, 1.7B, 8B, 14B; \citealp{qwen2025qwen3}), \texttt{Llama-3} (\texttt{3.2-3B}, \texttt{3.1-8B}; \citealp{dubey2024llama3}), \texttt{Gemma-2-2B} (alternating sliding-window attention; \citealp{gemma2024gemma2}), and \texttt{Mistral-7B-v0.3} \citep{jiang2023mistral}, under \texttt{bfloat16} greedy decoding. Calibrated $\Hbind$ heads frozen on $D_{\mathrm{cal}}$ (Eq.~\ref{eq:auroc}) are reused zero-shot for controlled extraction, 32K scaling, Agent JSON, prose, similarity stress, and Chinese briefings (with fixed closed-form constants in adaptive tracks). Multi-document QA uses a separate mid-layer attention and first-token entropy gate calibrated on 50 examples, while free-form summarization uses a layer-range controller updating active entities online (Appendix~\ref{app:algo}).

\paragraph{Benchmarks Across Three Regimes.}
We evaluate across three regimes and diagnostic ablations: \textbf{(1)~Long\hy Context Reports:} controlled multi\hy entity extraction (13 models, $N=270$), 1.4K--32K Wikipedia haystacks (six 7B--14.8B models), free\hy form 3\hy paragraph summarization (60 docs, 540 facts), and zero\hy shot \texttt{EN}$\to$\texttt{ZH} briefings (180 slots). \textbf{(2)~Agent Tools \& Prose:} 6\hy tool Agent JSON (210 slots) and template\hy free prose (180 slots). \textbf{(3)~Entity Similarity \& Multi\hy Doc QA:} five\hy level similarity stress test L1 ($S=0.195$) $\to$ L5 homonyms ($S_{\mathrm{lex}}=1.0$, 3,500 slots); HotpotQA \citep{yang2018hotpotqa}, 2Wiki\-Multi\-Hop\-QA \citep{ho2020constructing}, and MuSiQue \citep{trivedi2022musique} ($N=200$ each $\times$ 4 locators incl.\ dense \texttt{all-MiniLM-L6-v2}; 21 pairs) plus same\hy aligner controls on 400 unique Wikipedia questions (200 HotpotQA + 200 2Wiki $\times$ 3 flagships $\times$ 2 tiers = 1,200 evaluations/tier); plus Retrieval\hy Head dissection, closed\hy form calibration (1,890 + 540 slots), blind unknown\hy perturbation flip stress (0\%--50\%), sparsity scans, and causal head ablations.

\paragraph{Baselines and Evaluation Metrics.}
We compare against eight baselines: Direct greedy decoding, Lookback Lens \citep{chuang2024lookback}, CAD \citep{shi2024trusting}, DoLa \citep{chuang2024dola}, PASTA \citep{zhang2024pasta}, SpotLight \citep{venkateswaran2025spotlight}, Self-Refine \citep{madaan2023selfrefine}, and unbraked Always-Rebind. We report Normalized Exclusive-Match accuracy (normalized exact match or gold containment excluding all competitor values; F1 $\ge 0.5$ on multi-doc QA), Cross-Entity Swap Rate, 1,000-bootstrap 95\% CI AUROC, exact two-sided McNemar $p$-values \citep{mcnemar1947note}, \texttt{uniq-4g} fluency, CUDA-synchronized latency, and peak GPU VRAM.

%% file: sections/04_results.tex
\section{Experimental Results and Analysis}
\label{sec:results}

\begin{table*}[t]
\centering
\scriptsize
\setlength{\tabcolsep}{3.2pt}
\renewcommand{\arraystretch}{1.04}
\resizebox{\textwidth}{!}{%
\begin{tabular}{lcccccccccc}
\toprule
\textbf{Model (Layers$\times$Heads)} & \textbf{Arch.} & \textbf{Unif.} & \textbf{Top-5\% AUROC} & \textbf{Direct (Swap)} & \textbf{CAD} & \textbf{DoLa} & \textbf{SpotL.} & \textbf{PASTA} & \textbf{Sp-BCAS (Swap)} & \textbf{Adp-$\beta^*$ (W:L)} \\
\midrule
\texttt{Qwen2.5-0.5B} (24$\times$14) & Q2.5 & .761 & \textbf{.9479} & 37.4 (53.3) & 40.4 & --- & --- & --- & \textbf{97.4} (1.5) & --- \\
\texttt{Qwen3-0.6B} (28$\times$16)   & Q3   & .913 & \textbf{.9782} & 48.1 (38.9) & 46.7 & --- & --- & --- & \textbf{90.0} (3.7) & --- \\
\texttt{Qwen2.5-1.5B} (28$\times$12) & Q2.5 & .873 & \textbf{.9768} & 75.6 (18.5) & 75.2 & 72.2 & 95.9 & 97.4 & \textbf{97.8} (0.4) & \textbf{97.8} (60:0) \\
\texttt{Qwen3-1.7B} (28$\times$16)   & Q3   & .934 & \textbf{.9744} & 77.4 (14.8) & 75.6 & --- & --- & --- & \textbf{99.6} (0.4) & --- \\
\texttt{Gemma-2-2B} (26$\times$8)    & Gem2 & .866 & \textbf{.9717} & 79.6 (15.9) & 79.6 & 79.3 & 97.8 & 97.4 & 96.3 (2.2) & \textbf{97.4} (48:0) \\
\texttt{Qwen2.5-3B} (36$\times$16)   & Q2.5 & .808 & \textbf{.9752} & 83.0 (9.3)  & 83.7 & --- & --- & --- & \textbf{95.2} (0.0) & --- \\
\texttt{Llama-3.2-3B} (28$\times$24) & Lla3 & .858 & \textbf{.9705} & 85.9 (11.1) & 84.1 & 84.4 & 96.3 & 97.0 & \textbf{98.2} (0.7) & 96.7 (29:0) \\
\midrule
\rowcolor{hlbg}
\texttt{Qwen2.5-7B} (28$\times$28)   & Q2.5 & .818 & \textbf{.9461} & 77.8 (8.2)  & 76.3 & 77.0 & 85.2 & 88.1 & \textbf{88.5} (1.9) & 86.7 (24:0) \\
\rowcolor{hlbg}
\texttt{Mistral-7B} (32$\times$32)   & Mist & .890 & \textbf{.9535} & 84.4 (13.0) & 85.6 & 83.3 & 95.2 & \textbf{99.6} & \textbf{99.6} (0.4) & 98.9 (39:0) \\
\rowcolor{hlbg}
\texttt{Llama-3.1-8B} (32$\times$32) & Lla3 & .973 & \textbf{.9991} & 95.6 (3.3)  & 94.4 & 93.7 & 98.9 & 99.3 & \textbf{99.3} (0.4) & 98.5 (9:1) \\
\rowcolor{hlbg}
\texttt{Qwen3-8B} (36$\times$32)     & Q3   & .858 & \textbf{.9973} & 94.8 (4.8)  & 94.8 & 94.1 & \textbf{100.0} & \textbf{100.0} & \textbf{100.0} (0.0) & \textbf{100.0} (14:0) \\
\midrule
\rowcolor{subbg}
\texttt{Qwen2.5-14B} (48$\times$40)  & Q2.5 & ---  & \textbf{.8814} & 98.5 (1.1)  & ---  & ---  & ---   & ---   & \textbf{100.0} (0.0) & \textbf{100.0} (4:0) \\
\rowcolor{subbg}
\texttt{Qwen3-14B} (40$\times$40)    & Q3   & ---  & \textbf{.8111} & 96.7 (3.0)  & ---  & ---  & ---   & ---   & \textbf{100.0} (0.0) & \textbf{100.0} (9:0) \\
\bottomrule
\end{tabular}}
\caption{\textbf{Controlled multi-entity binding across 13 models and 5 architectures (0.5B--14.8B, $N=270$; \%).} Top-5\% heads reach 0.9461--0.9991 swap-vs-correct AUROC (0.5B--8B); 14.8B rows compute all-slot swap AUROC (non-swap errors as negatives; any-error 0.8348--0.9070). With only 1--3 cal errors at 14.8B (142 tied at 1.0 on \texttt{Qwen2.5-14B}, Top-5\%=96 broken by layer/head), single-head uniqueness is not claimed. Both 14.8B models hit 100.0\% (0.0\% swap) under Sp-BCAS and Adp-$\beta^*$ (223:1 unified; 229:1 Table~\ref{tab:app_wp3}; 13:0 at 14.8B); CAD gets 0/11 sig.\ gains, DoLa drops 7/7.}
\label{tab:expA}
\end{table*}

\subsection{Main Effectiveness Across Architectures, 32K Contexts, Agents, and Noisy RAG}
\label{sec:res_main}

\paragraph{Controlled Multi-Entity Binding (0.5B--14.8B).}
Table~\ref{tab:expA} (Appendix Figure~\ref{fig:supp_expA}) shows that Top-5\% Sparse Binding Heads separate cross-entity swaps from faithful outputs at 0.9461--0.9991 AUROC across all 11 models (0.5B--8B, far exceeding uniform averaging 0.761--0.973) and retain 0.8111--0.8814 swap AUROC (0.8348--0.9070 any-error) on 14.8B checkpoints despite only 1--3 calibration errors. With fixed strength, steering the top 15\% of heads reduces the macro-average swap rate across the 13 models from 15.0\% to 0.9\% and raises accuracy to 88.5\%--100.0\% (reaching 100.0\%, 0.0\% swap on \texttt{Qwen3-8B}, \texttt{Qwen2.5-14B}, and \texttt{Qwen3-14B}; $+60.0$\,pp on \texttt{Qwen2.5-0.5B}), whereas CAD yields 0/11 significant gains and DoLa degrades 7/7 models.

\begin{figure}[t]
\centering
\includegraphics[width=0.77\columnwidth]{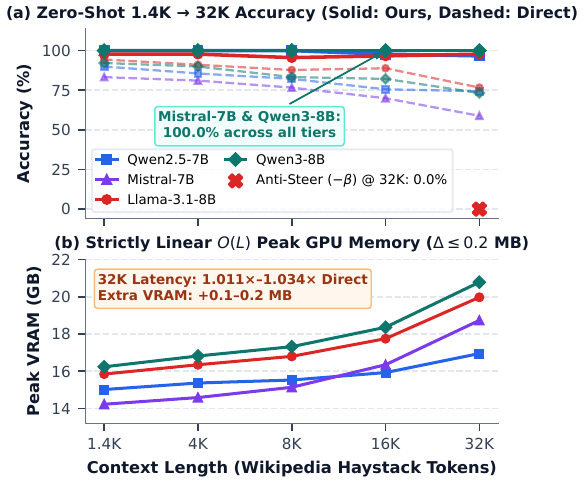}
\caption{\textbf{Zero-shot 1.4K$\to$32K scaling and linear $O(L)$ GPU memory (four 7B--8B models).} 1.4K-frozen heads hold 100.0\% (0.0\% swap) across all tiers on \texttt{Mistral-7B} and \texttt{Qwen3-8B} ($+41.1$/$+26.7$\,pp at 32K); Anti-Steer collapses all models to 0.0\% ($\le 0.2$\,MB VRAM, 1.01--1.03$\times$ latency).}
\label{fig:32k}
\end{figure}

\paragraph{Zero-Shot 1.4K$\to$32K Extrapolation (Up to 14.8B).}
Figure~\ref{fig:32k} and Table~\ref{tab:app_32k} evaluate short-to-long circuit reuse across six 7B--14.8B models up to 32K tokens. Native Direct drops sharply at 32K even at 14.8B: 58.9\% (\texttt{Mistral-7B}), 73.3\% (\texttt{Qwen3-8B}), 80.0\% (20.0\% swap, \texttt{Qwen2.5-14B}), and 83.3\% (12.2\% swap, \texttt{Qwen3-14B}), while CAD stalls at 16K (86.7\% on both 14.8B models). Without recalibration, 1.4K-frozen $\Hbind$ holds 93.3\%--100.0\% under fixed $\beta$ (98.9\% \texttt{Qwen2.5-14B}, 97.8\% \texttt{Qwen3-14B}) and 96.7\%--100.0\% under log-scaled $\beta$---reaching \textbf{100.0\% (0.0\% swap)} on \texttt{Mistral-7B} ($+41.1$\,pp), \texttt{Qwen3-8B} ($+26.7$\,pp), \texttt{Qwen2.5-14B} ($+20.0$\,pp, 18:0, $p=7.6\times 10^{-6}$), and \texttt{Qwen3-14B} ($+16.7$\,pp, 15:0, $p=6.1\times 10^{-5}$). Anti-Steer drops 7B--8B to 0.0\% and 14.8B to 13.3\%--56.7\%. Peak VRAM adds $\le 0.4$\,MB at 32K (34,938 vs.\ 34,939\,MB on \texttt{Qwen2.5-14B}) at 1.011$\times$--1.041$\times$ latency.

\paragraph{Agent JSON, Prose, Free-Form, and Cross-Lingual Transfer.}
Across 7 models (Tables~\ref{tab:app_wp4}, \ref{tab:app_expB}; Fig.~\ref{fig:supp_ff_zh}): (i)~on 6-tool Agent JSON (210 slots), Sparse-BCAS hits 99.1\%--100.0\% with 0.0\% swap on 7/7 models (CAD drops \texttt{Llama-3.1-8B} to 96.2\%); (ii)~on template-free prose (180 slots), 95.6\%--100.0\% with 0.0\% swap on 6/7 models; (iii)~on continuous three-paragraph summarization (540 facts), Dynamic-BCAS cuts swaps on 7/7 models (36.5\%$\to$20.2\% \texttt{Qwen2.5-1.5B}, 22.6\%$\to$7.4\% \texttt{Gemma-2-2B}) without raising \texttt{uniq-4g} repetition on 6/7 models at 0\% prompt overhead (vs.\ Self-Refine $+109\%$), though 3/7 show a swap-vs-omission trade-off ($-1.8$ to $-6.9$\,pp recall); and (iv)~zero-shot EN$\to$ZH transfer (180 slots) yields 0.0\% swap on 6/7 models (100.0\% on \texttt{Gemma-2-2B}, \texttt{Mistral-7B}, \texttt{Qwen3-8B}).

\begin{figure*}[t]
\centering
\includegraphics[width=0.80\textwidth]{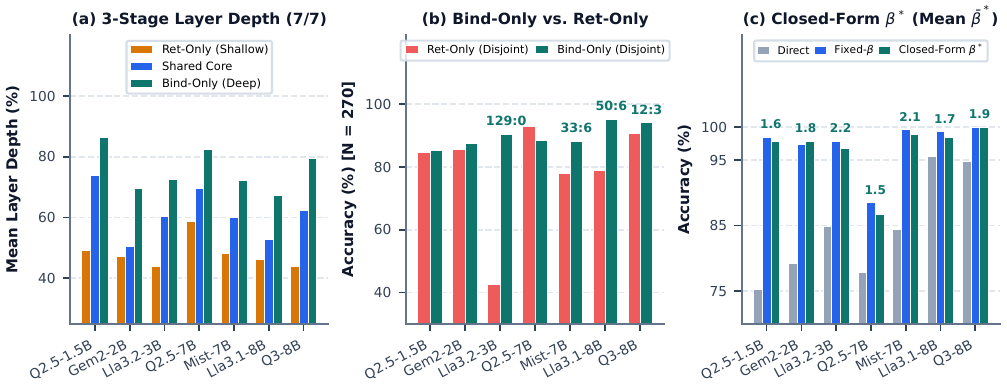}
\caption{\textbf{Binding vs.\ Retrieval Heads (a--b) and closed-form $\beta_t^*$ (c) across 7 models.} \textbf{(a)}~All 7 models obey the 3-stage depth ordering (\texttt{Ret-Only} $<$ \texttt{Shared Core} $<$ \texttt{Bind-Only}). \textbf{(b)}~Disjoint \texttt{Bind-Only} heads outperform equal-sized \texttt{Ret-Only} heads (up to 129:0). \textbf{(c)}~Closed-form $\beta_t^*$ (Eq.~\ref{eq:betastar}) matches grid-searched Fixed-$\beta$ at half the bias with 229:1 wins-to-regressions across 1,890 slots.}
\label{fig:wp2wp3}
\end{figure*}

\begin{figure}[t]
\centering
\includegraphics[width=0.77\columnwidth]{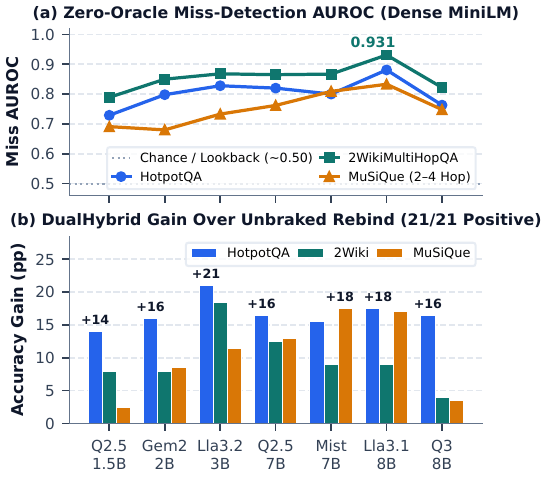}
\caption{\textbf{Open-domain multi-document QA under dense \texttt{all-MiniLM-L6-v2} retrieval across 21 model-dataset pairs ($N=200$ each).} \textbf{(a)}~High $\SC$ acts as a zero-oracle retriever-miss detector (AUROC up to 0.931 on \texttt{Llama-3.1-8B} 2Wiki). \textbf{(b)}~DualHybrid + AttnRecovery outperforms unbraked steering on all 21/21 settings (up to $+21.0$\,pp).}
\label{fig:rag}
\end{figure}

\begin{figure*}[t]
\centering
\includegraphics[width=0.83\textwidth]{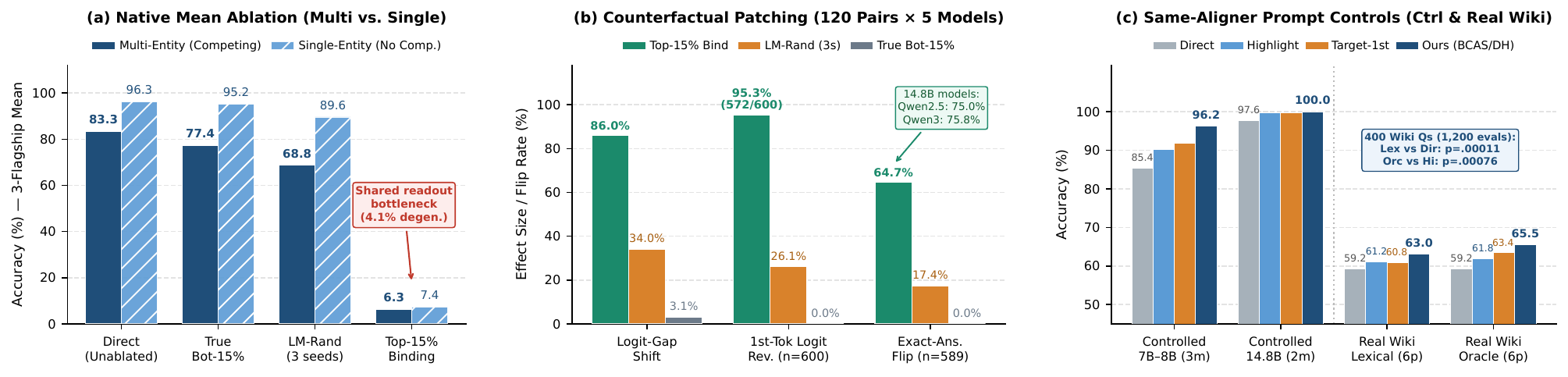}
\caption{\textbf{Causal verification and same-aligner controls across 7B--14.8B models and real Wikipedia QA (Tables~\ref{tab:app_a100_causal}--\ref{tab:app_real_wiki}).} \textbf{(a)}~Native mean ablation reveals a shared readout bottleneck (4.1\% degen.) vs.\ 3-seed layer-matched random and Bottom-15\%. \textbf{(b)}~Same 120 unique pairs across 5 models (600 evals): Top-15\% yields 381/589 (64.7\%) exact-answer flips (vs.\ 303/1,767 for layer-matched random heads (17.1\% pooled, 17.4\% macro-average shown in the plot) and 0/589 for Bottom-15\%) and 572/600 (95.3\%) first-step logit reversals. \textbf{(c)}~Same-aligner prompt controls on controlled (7B--14.8B) and 400 Wikipedia questions (1,200 evals/tier; Oracle Always-Rebind = 71.6\%, Table~\ref{tab:app_real_wiki}).}
\label{fig:causal_main}
\end{figure*}

\paragraph{Open\hy Domain Multi\hy Doc QA Under Noisy Retrieval.}
Across 21 model--dataset pairs with dense retrieval, DualHybrid with AttnRecovery improves on Always-Rebind in every setting, raising macro-average accuracy from 37.93\% to 50.19\%. Direct averages 50.24\%. Span-Conflict predicts retrieval misses with AUROC up to 0.931 (Figure~\ref{fig:rag} and Table~\ref{tab:app_rag}). On 400 unique Wikipedia questions (200 HotpotQA + 200 2Wiki $\times$ 3 flagships = 1,200 evals/tier; Figure~\ref{fig:causal_main}c, Table~\ref{tab:app_real_wiki}), DualHybrid reaches 63.0\% under lexical retrieval vs.\ 59.2\% Direct (question-level $p=0.00011$, 95\% CI $[+1.92,+5.75]$\,pp), 61.2\% Highlight ($p=0.117$), 60.8\% Target-First ($p=0.055$), and 60.8\% Rebind ($p=0.101$), with prompt-control gaps inconclusive at the question level; static 1.4K Sparse-BCAS alone scores 57.5\% ($-1.7$\,pp vs.\ Direct), attributing lexical gains to DualHybrid routing. With gold Oracle spans, direct Always-Rebind is best (71.6\% vs.\ 65.5\% DualHybrid, $p<10^{-4}$), while DualHybrid still beats Direct ($+6.33$\,pp, $p<10^{-4}$) and Highlight ($+3.67$\,pp, $p=0.00076$).

\subsection{Circuit Dissection and Similarity Stress}
\label{sec:res_mech}

\paragraph{Binding Heads vs.\ Retrieval Heads.}
To test whether Sparse Binding Heads are distinct from verbatim Retrieval Heads \citep{wu2025retrieval}, we measure equal-sized head overlap and normalized layer depth across all 7 models (Figure~\ref{fig:wp2wp3}a--b, Appendix Table~\ref{tab:app_wp2}). Equal-sized Top-20 IoU is modest (0.143--0.333; Top-15\% IoU 0.282--0.476), and all 7/7 models obey an identical three-stage depth hierarchy: \texttt{Ret-Only} heads lie shallowest (43.8\%--58.8\% normalized depth), the \texttt{Shared Core} occupies mid-layers (50.6\%--73.9\%), and \texttt{Bind-Only} heads sit deepest (67.3\%--86.4\%). Steering solely on disjoint \texttt{Bind-Only} heads decisively outperforms equal-sized \texttt{Ret-Only} sets on \texttt{Llama-3.2-3B} (90.4\% vs.\ 42.6\%, 129:0, $p=2.9\times 10^{-39}$), \texttt{Llama-3.1-8B} (95.2\% vs.\ 78.9\%, 50:6, $p=1.0\times 10^{-9}$), \texttt{Mistral-7B} (88.1\% vs.\ 78.1\%, 33:6, $p=1.4\times 10^{-5}$), and \texttt{Qwen3-8B} (94.1\% vs.\ 90.7\%, 12:3, $p=0.035$).

\paragraph{Five-Level Entity-Similarity Stress Test.}
Varying target-vs-competitor similarity across five levels (3,500 slots; Fig.~\ref{fig:sim}, Table~\ref{tab:app_sim}), native accuracy holds from unrelated L1 ($S=0.195$) to sub-versions L4 ($S=0.726$) then cliffs at homonyms L5 ($S_{\mathrm{lex}}=1.0$, 37\%--57\% on 6/7 models). Under shared thresholds, mean steering strength varies by model at L1 (0.00--1.64) and L2 (0.58--1.90), then reaches $2.19$--$2.57$ at L5, gaining $+16$ to $+58$\,pp (41\%$\to$99\% \texttt{Qwen3-8B}, 45\%$\to$96\% \texttt{Qwen2.5-1.5B}, 78\%$\to$100\% \texttt{Mistral-7B}) and beating PASTA on 6/7 models (up to $+15$\,pp).

\subsection{Calibration, Ablations, and Efficiency}
\label{sec:res_ablation}

\paragraph{Zero\hy Grid\hy Search Closed\hy Form $\beta_t^*$ Calibration.}
Across 7 models (1,890 slots; Figure~\ref{fig:wp2wp3}c, Appendix Table~\ref{tab:app_wp3}), Eq.~(\ref{eq:betastar}) with fixed global constants halves average bias ($\bar{\beta}^*=1.50$--$2.18$ vs.\ grid-searched $\beta\in[2.0,6.0]$) while matching grid-search accuracy (96.7\%--100.0\% on 6/7 models) with 229:1 wins-to-regressions vs.\ Direct (zero regressions on 6/7 models; Table~\ref{tab:app_wp3}).

\paragraph{Alignment Perturbation Stress and Sparsity Ablation.}
Figure~\ref{fig:a5a7} and Table~\ref{tab:app_a5a7} test alignment noise and steering structure. Under $\pm 10$\hy token shifts, Sparse\hy BCAS varies by at most 0.7\,pp (7/7 models). Under 100\% blind unknown\hy perturbation 1\hy entity span flips on three flagships (zero label access, identical fixed\hy$\beta$ branch, clean\hy$D_{\mathrm{cal}}$ q95 brake), blind $\SC_0$ detects flips at 0.965--0.996 AUROC (mean 0.983; 5.1\% FPR / 90.0\% TPR): at 50\% flip, unbraked steering drops to 54.9\% while blind DualHybrid retains 85.4\% ($+30.5$\,pp, $p\le 4.2\times 10^{-18}$ on 3/3; $+4.8$\,pp over blind PASTA 80.6\%, sig.\ on \texttt{Qwen3-8B}/\allowbreak\texttt{Qwen2.5-7B}), at a modest clean brake cost (92.1\% vs.\ 95.7\%, $+5.9$\,pp above Direct). Ternary $\pm\beta$ matches or beats the stronger one-sided bias on 6/7 models (3 wins, 3 ties, 1 loss; $+5.6$\,pp over $-\beta$ on \texttt{Qwen2.5-1.5B}). Under exact full AUROC ranking (Figure~\ref{fig:a5a7}c), clean accuracy peaks at Top-15\% (96.3\% vs.\ 88.1\% at 100\%), while 100\% dense steering cuts 30\%-flip accuracy by $-1.5$ to $-10.7$\,pp.

\paragraph{Causal Role, Fair Controls, and Efficiency.}
Figure~\ref{fig:causal_main} and Tables~\ref{tab:app_causal}, \ref{tab:app_a100_causal}, \ref{tab:app_real_wiki} present our mechanistic controls (Top\hy 15\% beats 3\hy seed Random\hy 15\% on 7/7 models; Anti\hy Steer drops to 0.37\%). Without attention bias (A100\hy 80GB): (i)~\emph{native mean ablation} drops accuracy on three 7B--8B flagships in multi\hy entity (83.3\%$\to$6.3\% vs.\ 68.8\% layer\hy matched, 77.4\% Bottom\hy 15\%) and gold\hy isolated single\hy entity controls (length 0.89--0.91; 96.3\%$\to$7.4\% vs.\ 89.6\%/95.2\%) with 1.1\%--4.1\% degeneracy and 88.9\%--91.1\% omissions, indicating a shared readout bottleneck; (ii)~\emph{counterfactual patching} on the same 120 unique pairs across five 7B--14.8B models (600 evals; JSONLs archived) isolates attribution: step\hy 0 Top\hy 15\% patching flips originally correct outputs to the exact counterfactual answer in 381/589 cases (64.7\%; 75.0\% \texttt{Qwen2.5-14B}, 75.8\% \texttt{Qwen3-14B}; \texttt{Mistral}'s 60 numeric items keep original outputs) vs.\ 303/1,767 (17.1\% pooled; 17.4\% macro) layer\hy matched and 0/589 Bottom\hy 15\%, with auxiliary first\hy step two\hy token logit reversals of 572/600 (95.3\%; 86.0\% shift vs.\ 3.1\%/0\% Bottom\hy 15\%, shared\hy prefix caveat); (iii)~\emph{same-aligner controls} beat Highlight/Target-First on 7B--8B (96.2\% vs.\ 90.2\%/91.7\%; 52:4 vs.\ Highlight, $p\le 0.0078$) and hit 100.0\% at 14.8B (\texttt{Qwen3-14B} Target-First also 100.0\%); and (iv)~\emph{5-split calibration} gives 0.509--0.599 Jaccard and 0.924--0.983 AUROC (std $\le 0.017$), doc-cluster 95\% CIs $>0$ on 4/5 models. Single-KV SDPA adds $\le 0.4$\,MB VRAM at 32K (0.97$\times$--1.04$\times$ latency).

%% file: sections/05_related_conclusion.tex
\section{Related Work}
\label{sec:related}

\paragraph{Contextual Faithfulness and Attention Circuits.}
Prior faithfulness work targets \emph{context-vs-parametric} hallucination \citep{niu2024ragtruth}: Lookback Lens \citep{chuang2024lookback} tracks context-to-generation ratios, CAD \citep{shi2024trusting} contrasts contextual vs.\ context-free logits, DoLa \citep{chuang2024dola} contrasts layers, and Self-Refine \citep{madaan2023selfrefine} iterates critique; none resolves intra-context swaps in one pass (Table~\ref{tab:related}). Mechanistic work mapped Induction Heads \citep{olsson2022context}, short-sentence Binding IDs and subspaces \citep{feng2024binding,dai2024binding}, entrainment heads \citep{niu2025entrainment}, dynamic rebinding \citep{oh2026rebinding}, ITI \citep{li2023iti}, and Retrieval Heads \citep{wu2025retrieval}. Focusing on multi-entity binding competition (ICBI), we dissect Binding vs.\ Retrieval Heads across 7 models (evaluating 13 models up to 14.8B), showing consistent 3-stage depth ordering and zero-shot 1.4K$\to$32K reuse.

\paragraph{Post-Hoc Attention Steering.}
Closest to our method are PASTA \citep{zhang2024pasta}, AutoPASTA \citep{autopasta2024}, and SpotLight \citep{venkateswaran2025spotlight}. We establish five distinctions (Table~\ref{tab:related}): (i)~sparse 1.4K\hy localized Top\hy 15\% heads vs.\ uniform 100\% steering ($-20.4$\,pp on \texttt{Mistral-7B}); (ii)~ternary $\{+\beta,-\beta,0\}$ preserving $O$ vs.\ global non\hy target suppression ($-42$\,pp on \texttt{Llama-\allowbreak 3.2-\allowbreak 3B} L1); (iii)~closed\hy form $\beta_t^*$ (Prop.~\ref{prop:tilting}); (iv)~single-cache SDPA ($\le 0.4$\,MB additional peak memory at 32K); and (v)~Prop.~\ref{prop:trap}'s DualHybrid noisy\hy RAG brake.

\section{Conclusion}
\label{sec:conclusion}

We opened the attention circuit to diagnose and mitigate \emph{Intra-Context Cross-Entity Binding Interference (ICBI)} across 13 LLMs and 5 families (0.5B--14.8B). Entity attribution is causally mediated by Top\hy 15\% \emph{Sparse Binding Heads}---verified by multi/single ablation and 120 unique counterfactual pairs across five 7B--14.8B models (381/589 = 64.7\% exact\hy answer flips, 572/600 = 95.3\% logit reversals vs.\ 17.1\% pooled layer\hy matched, 0\% Bottom\hy 15\%)---deeper than Retrieval Heads and transferable zero\hy shot from 30 short 1.4K docs to 32K (100\% at 14.8B), JSON, prose, and Chinese. Sparse-BCAS delivers single-cache closed-form steering (Prop.~\ref{prop:tilting}), while DualHybrid improves lexical real Wikipedia QA over Direct ($p=0.00011$) and mitigates noisy-RAG losses (Prop.~\ref{prop:trap}; 21/21).

%% file: sections/06_limitations_ethics.tex
\clearpage
\section*{Limitations}

We identify four transparent scope boundaries of our framework:
\begin{enumerate}[leftmargin=1.15em,itemsep=1.5pt,topsep=2pt]
    \item \textbf{White-Box Attention Access:} Because Sparse-BCAS reads head-level $\SC_t$ and injects pre-softmax biases inside SDPA, it requires white-box access to open-weight models and cannot be applied directly to closed API-only black-box models.
    \item \textbf{Zero-Oracle Span Alignment:} While our zero-oracle aligners handle JSON tool logs, template-free prose, and BM25/MiniLM RAG without gold labels, highly implicit coreference without lexical or dense retrieval anchors remains challenging. As proved in Proposition~\ref{prop:trap} and verified on alignment-perturbation and multi-document QA benchmarks, our DualHybrid safety brake gracefully bounds error under severe alignment noise, though performance remains bounded by upstream retriever recall $r$.
    \item \textbf{Model Scale Ceiling (0.5B--14.8B):} Our experiments cover 13 open-weight models across 5 architectures up to 14.8B parameters (\texttt{Qwen2.5-14B-Instruct} and \texttt{Qwen3-14B}, including 120-pair counterfactual patching and zero-shot 32K extrapolation) on RTX~4090 and A100-80GB GPUs. While consistent mechanistic scaling across a 30$\times$ parameter span suggests persistence at larger scales, validating 32B--70B checkpoints is left to future work.
    \item \textbf{Scope of Binding Failures:} Our method targets \emph{intra-context} entity attribution swaps where evidence is present in context; it does not eliminate parametric knowledge gaps or unanswerable multi-hop questions whose supporting facts are absent from all retrieved passages.
\end{enumerate}

\section*{Ethical Considerations}

This work focuses strictly on improving contextual faithfulness, reducing cross-entity factual attribution errors in long-context summarization, concurrent AI-agent tool execution, and retrieval-augmented generation. All experiments use open-weight models and publicly available benchmarks (HotpotQA, 2WikiMultiHopQA, MuSiQue, Wikipedia) or synthetic enterprise-style briefings containing no personally identifiable information (PII). Because Anti-Steer ($-\beta$) demonstrates that reversing binding-head biases can intentionally induce swaps on white-box models, our method is intended solely as a defensive faithfulness mechanism and diagnostic audit tool in trusted deployment pipelines.

%% file: sections/appendix.tex
\counterwithin{figure}{section}
\counterwithin{table}{section}
\section{Complete Formal Mathematical Proofs}
\label{app:proofs}

\subsection{Proof of Proposition~\ref{prop:tilting}}
\label{app:proof1}

\begin{proof}
We establish Claims~(i)--(iii) of Proposition~\ref{prop:tilting} in five steps under the exact assumptions declared in Section~\ref{sec:theory}.

\paragraph{Step 1 (Partition Function Factorization).}
By definition of native softmax over $s_t \in \mathbb{R}^t$, let $Z_0 = \sum_{k=1}^{t} \exp(s_{t,k}) > 0$ so that $A_{t,j} = \exp(s_{t,j}) / Z_0$ and $\exp(s_{t,j}) = Z_0 A_{t,j}$ for every $j \in \{1,\dots,t\}$. Adding the ternary pre-softmax bias $b_j(\beta) \in \{+\beta,-\beta,0\}$ on the disjoint partition $T(e) \sqcup C(e) \sqcup O(e) = \{1,\dots,t\}$ transforms each unnormalized weight into $\exp(s_{t,j} + b_j(\beta)) = Z_0 A_{t,j} e^{b_j(\beta)}$. Summing over all $t$ indices yields the new normalizing constant:
\begin{equation}
\begin{aligned}
Z_{\mathrm{new}}(\beta) &= Z_0 \!\Big(e^{\beta}\!\textstyle\sum_{j\in T} A_{t,j} + e^{-\beta}\!\textstyle\sum_{j\in C} A_{t,j} \\
&\quad + \textstyle\sum_{j\in O} A_{t,j}\Big) = Z_0 Z(\beta).
\end{aligned}
\label{eq:proof1_z}
\end{equation}
Since $M_T, M_C > 0$, $M_O \ge 0$, and $e^{\pm \beta} > 0$, we have $Z(\beta) > 0$ strictly for all $\beta \ge 0$. Cancelling $Z_0 > 0$ gives the tilted attention distribution:
\begin{equation}
\tilde{A}_{t,j}(\beta) = \frac{Z_0 A_{t,j} e^{b_j(\beta)}}{Z_0 Z(\beta)} = \frac{A_{t,j} e^{b_j(\beta)}}{Z(\beta)}.
\label{eq:proof1_att}
\end{equation}

\paragraph{Step 2 (Proof of Claim~(ii): Exact Intra-Span Ratio Invariance).}
Let $S \in \{T(e), C(e), O(e)\}$ and take any two indices $j_1, j_2 \in S$ with $A_{t,j_2} > 0$. Because $b_j(\beta)$ takes a single region-constant value $b_S \in \{+\beta, -\beta, 0\}$ on $S$, both $e^{b_S} > 0$ and $Z(\beta) > 0$ cancel identically:
\begin{equation}
\frac{\tilde{A}_{t,j_1}(\beta)}{\tilde{A}_{t,j_2}(\beta)}
= \frac{A_{t,j_1} e^{b_S} / Z(\beta)}{A_{t,j_2} e^{b_S} / Z(\beta)}
= \frac{A_{t,j_1}}{A_{t,j_2}}.
\end{equation}
Thus every pairwise relative attention weight inside $T$, inside $C$, and inside neutral tokens $O$ is strictly invariant to $\beta$.

\paragraph{Step 3 (Proof of Claim~(i): Exact Exponential Odds Tilting).}
Summing Eq.~(\ref{eq:proof1_att}) over $C(e)$ and $T(e)$ gives $\tilde{M}_C(\beta) = e^{-\beta} M_C / Z(\beta) > 0$ and $\tilde{M}_T(\beta) = e^{\beta} M_T / Z(\beta) > 0$. Taking their ratio cancels $Z(\beta)$ identically:
\begin{align}
\frac{\SCtilde(\beta)}{1 - \SCtilde(\beta)}
&= \frac{\tilde{M}_C(\beta)}{\tilde{M}_T(\beta)}
= \frac{e^{-\beta} M_C / Z(\beta)}{e^{\beta} M_T / Z(\beta)} \nonumber \\
&= e^{-2\beta}\frac{M_C}{M_T}
= e^{-2\beta}\frac{\SC_0}{1 - \SC_0}.
\end{align}
Taking natural logarithms of both sides yields $\logit(\SCtilde(\beta)) = \logit(\SC_0) - 2\beta$, where $\logit(u) = \ln(u/(1-u))$. Applying the inverse logistic sigmoid $\sigma(z) = (1+e^{-z})^{-1}$ yields Eq.~(\ref{eq:odds}): $\SCtilde(\beta) = \sigma(\logit(\SC_0) - 2\beta)$.

\paragraph{Step 4 (Strict Monotonicity).}
Because $M_T, M_C > 0$ implies $\SCtilde(\beta) \in (0,1)$ for all $\beta \ge 0$, differentiating Eq.~(\ref{eq:odds}) via $\sigma'(z)=\sigma(z)(1-\sigma(z))$ gives
\begin{equation}
\frac{\mathrm{d}\SCtilde(\beta)}{\mathrm{d}\beta} = -2\,\SCtilde(\beta)\big(1\!-\!\SCtilde(\beta)\big) < 0,\; \forall \beta \ge 0.
\end{equation}
Hence $\SCtilde(\beta)$ is strictly decreasing and maps $[0,\infty)$ bijectively onto $(0, \SC_0]$.

\paragraph{Step 5 (Proof of Claim~(iii): Feasible Closed-Form Optimum and Clipped Minimizer).}
Suppose $\SC_0 > \tau_{\mathrm{trig}} \ge \tau_{\mathrm{target}} > 0$. Since $\logit(\cdot)$ is strictly increasing on $(0,1)$,
\begin{equation}
\begin{aligned}
&\SCtilde(\beta) \le \tau_{\mathrm{target}} \\
&\iff \logit(\SC_0) - 2\beta \le \logit(\tau_{\mathrm{target}}) \\
&\iff \beta \ge \beta_{\mathrm{raw}}^* \\
&\qquad := \tfrac{1}{2}\big[\logit(\SC_0) - \logit(\tau_{\mathrm{target}})\big] > 0.
\end{aligned}
\end{equation}
Case~1 (Feasible, $\beta_{\mathrm{raw}}^* \le \beta_{\max}$): $\beta_t^* = \beta_{\mathrm{raw}}^*$ is the unique minimum non-negative strength attaining $\SCtilde(\beta)\le\tau_{\mathrm{target}}$. Case~2 (Capped, $\beta_{\mathrm{raw}}^* > \beta_{\max}$): by strict monotonicity (Step~4), $\SCtilde(\beta) > \tau_{\mathrm{target}}$ for all $\beta\in[0,\beta_{\max}]$ and $\beta_t^*=\beta_{\max}$ uniquely minimizes $\SCtilde(\beta)$ over $[0,\beta_{\max}]$ (for $\tau_{\mathrm{target}}=0.02, \beta_{\max}=4.5$, capping occurs only when $\SC_0 > \sigma(\logit(0.02)+9) \approx 0.994$). Multiplying by $\ind[\SC_0 > \tau_{\mathrm{trig}}]$ yields Eq.~(\ref{eq:betastar}). In multi-head deployment, Eq.~(\ref{eq:betastar}) is applied as a plug-in mean-field rule using mean $\SC_0(H_{\mathrm{diag}})$ (since $\sigma(\logit(\bar{s})-2\beta)$ approximates $\frac{1}{K}\sum_h \sigma(\logit(s_h)-2\beta)$ across layers).
\end{proof}

\subsection{Proof of Proposition~\ref{prop:trap}}
\label{app:proof2}

\begin{proof}
We establish Claims~(i)--(ii) of Proposition~\ref{prop:trap} in five steps via Bayes' rule and differential calculus.

\paragraph{Step 1 (Total Trigger Probability and Bayes Posterior).}
Because $r = P(R=1) \in (0,1)$ and $\alpha_{\mathrm{drift}}, \gamma_{\mathrm{miss}} > 0$, the Law of Total Probability guarantees a strictly positive trigger probability:
\begin{equation}
P(H_{\SC}=1) = r\alpha_{\mathrm{drift}} + (1-r)\gamma_{\mathrm{miss}} > 0.
\end{equation}
By Bayes' theorem, the posterior hit and miss probabilities conditional on $H_{\SC}=1$ are
\begin{align}
P(R\!=\!1 \mid H_{\SC}\!=\!1) &= \frac{r\alpha_{\mathrm{drift}}}{r\alpha_{\mathrm{drift}} + (1\!-\!r)\gamma_{\mathrm{miss}}}, \\
P(R\!=\!0 \mid H_{\SC}\!=\!1) &= \frac{(1\!-\!r)\gamma_{\mathrm{miss}}}{r\alpha_{\mathrm{drift}} + (1\!-\!r)\gamma_{\mathrm{miss}}}.
\end{align}

\paragraph{Step 2 (Conditional Expected Net Gain of Unbraked Hard-Rebind).}
Conditional on a high-conflict trigger ($H_{\SC}=1$), let $g = \mathrm{Acc}_{\mathrm{steer}|R=1,H=1} - \mathrm{Acc}_{\mathrm{dir}|R=1,H=1} \in (0, 1-p_{m|1}]$ denote the actual conditional accuracy gain on retriever hits ($R=1$) and $d = \mathrm{Acc}_{\mathrm{dir}|R=0,H=1} - \mathrm{Acc}_{\mathrm{steer}|R=0,H=1} \in (0, p_{m|0}]$ denote the conditional accuracy loss from blocking self-rescue on misses ($R=0$). Taking expectation over $R \mid (H_{\SC}=1)$ gives
\begin{equation}
\begin{aligned}
\Delta\mathrm{Acc}(H_{\SC}=1) &= P(R\!=\!1|H_{\SC}\!=\!1)\,g \\
&\quad - P(R\!=\!0|H_{\SC}\!=\!1)\,d \\
&= \frac{r\,g\,\alpha_{\mathrm{drift}} - (1-r)\,d\,\gamma_{\mathrm{miss}}}{r\alpha_{\mathrm{drift}} + (1-r)\gamma_{\mathrm{miss}}}.
\end{aligned}
\end{equation}

\paragraph{Step 3 (Proof of Claim~(i): Critical Recall Threshold $r^*$).}
Multiplying $\Delta\mathrm{Acc}(H_{\SC}=1) < 0$ by the strictly positive denominator $P(H_{\SC}=1) > 0$ yields the equivalent inequalities:
\begin{equation}
\begin{aligned}
&r\,g\,\alpha_{\mathrm{drift}} < (1-r)\,d\,\gamma_{\mathrm{miss}} \\
&\Longleftrightarrow\; r < r^* = \frac{d\,\gamma_{\mathrm{miss}}}{d\,\gamma_{\mathrm{miss}} + g\,\alpha_{\mathrm{drift}}} \in (0,1).
\end{aligned}
\end{equation}
Under the idealized Hard-Rebind model ($g = 1-p_{m|1}$, $d = p_{m|0}$), this specializes exactly to Eq.~(\ref{eq:rstar}): $r^*_{\mathrm{ideal}} = p_{m|0}\gamma_{\mathrm{miss}} / [p_{m|0}\gamma_{\mathrm{miss}} + (1-p_{m|1})\alpha_{\mathrm{drift}}]$. Moreover, whenever real hit recovery is sub-ideal ($g \le 1-p_{m|1}$) while misses incur full suppression loss ($d = p_{m|0}$), $r^* \ge r^*_{\mathrm{ideal}}$, so $r < r^*_{\mathrm{ideal}}$ remains a strict sufficient condition for degradation.

\paragraph{Step 4 (Proof of Claim~(ii): Capability-Dependent Risk).}
Under the idealized model with $B = (1-p_{m|1})\alpha_{\mathrm{drift}} > 0$, differentiating $r^*_{\mathrm{ideal}}(p_{m|0}) = p_{m|0}\gamma_{\mathrm{miss}} / (p_{m|0}\gamma_{\mathrm{miss}} + B)$ via the quotient rule gives
\begin{equation}
\begin{aligned}
\frac{\partial r^*_{\mathrm{ideal}}}{\partial p_{m|0}}
&= \frac{\gamma_{\mathrm{miss}}(p_{m|0}\gamma_{\mathrm{miss}}+B) - p_{m|0}\gamma_{\mathrm{miss}}^2}{(p_{m|0}\gamma_{\mathrm{miss}}+B)^2} \\
&= \frac{\gamma_{\mathrm{miss}}\,B}{(p_{m|0}\gamma_{\mathrm{miss}}+B)^2} > 0.
\end{aligned}
\end{equation}
Thus stronger self-rescuing LLMs (higher $p_{m|0}$) possess a strictly higher critical recall threshold $r^*$ and suffer steeper risk under unbraked steering when $r < r^*$.

\paragraph{Step 5 (Miss-Alarm Regime Shift and Necessity of DualHybrid).}
Whenever $\gamma_{\mathrm{miss}} > \alpha_{\mathrm{drift}}$, the likelihood ratio $\gamma_{\mathrm{miss}}/\alpha_{\mathrm{drift}} > 1$ implies
\begin{equation}
\frac{P(R\!=\!0\mid H_{\SC}\!=\!1)}{1-r}
= \frac{\gamma_{\mathrm{miss}}}{r\alpha_{\mathrm{drift}} + (1\!-\!r)\gamma_{\mathrm{miss}}} > 1,
\end{equation}
so high $\SC_0$ strictly elevates the posterior probability of a retriever miss above the prior $1-r$, transforming $\SC_0$ into a zero-oracle miss detector (empirically achieving dense AUROC up to 0.931). Routing $H_{\SC}=1$ queries through context-preserving Soft-BCAS / AttnRecovery removes the $-d$ suppression penalty whenever $r < r^*$.
\end{proof}

\clearpage
\onecolumn
\makeatletter
\setlength{\@fptop}{0pt}
\setlength{\@fpsep}{10pt}
\setlength{\@fpbot}{0pt plus 1fil}
\makeatother
\section{Complete Algorithms}
\label{app:algo}

\noindent
\begin{minipage}[t]{0.485\textwidth}\vspace{0pt}
\footnotesize
\renewcommand{\arraystretch}{1.14}
\begin{tabular}{@{}>{\raggedright\arraybackslash}p{\textwidth}@{}}
\toprule
\textbf{Algorithm 1: Zero-Leakage 1.4K Offline Calibration of $\Hbind$} \\
\midrule
\textbf{Input:} Pretrained white-box LLM $\mathcal{M}$ ($L$ layers, $H$ heads); disjoint 1.4K English calibration set $D_{\mathrm{cal}}$ (30 docs, 90 slots). \\
\textbf{Output:} Frozen diagnostic heads $H_{\mathrm{diag}}$ (Top-5\%) and steering circuit $\Hbind$ (Top-15\%). \\
\textbf{1:} \textbf{for} each slot $i \in D_{\mathrm{cal}}$ \textbf{do} \\
\textbf{2:} \quad Partition prompt indices into $T(e_i) \sqcup C(e_i) \sqcup O(e_i)$ via zero-oracle aligner. \\
\textbf{3:} \quad Run native \texttt{bf16} greedy decode; record binary error label $y_i \in \{0,1\}$ and $\SC_i^{(\ell,h)}$ via Eq.~(\ref{eq:sc}) for all $(\ell,h)$. \\
\textbf{4:} \textbf{end for} \\
\textbf{5:} \textbf{for} each head $(\ell,h) \in \{1,\dots,L\}\times\{1,\dots,H\}$ \textbf{do} \\
\textbf{6:} \quad Compute Mann--Whitney $\mathrm{AUROC}(\ell,h)$ separating $D_{\mathrm{cal}}^+$ ($y_i=1$) vs.\ $D_{\mathrm{cal}}^-$ ($y_i=0$) via Eq.~(\ref{eq:auroc}). \\
\textbf{7:} \textbf{end for} \\
\textbf{8:} Rank all $L\times H$ heads descending by $\mathrm{AUROC}(\ell,h)$; freeze Top-5\% as $H_{\mathrm{diag}}$ and Top-15\% as $\Hbind$. \\
\textbf{9:} \textbf{return} $(H_{\mathrm{diag}}, \Hbind)$ (zero-shot reused on 32K, JSON, prose, ZH). \\
\bottomrule
\end{tabular}
\end{minipage}\hfill
\begin{minipage}[t]{0.485\textwidth}\vspace{0pt}
\footnotesize
\renewcommand{\arraystretch}{1.14}
\begin{tabular}{@{}>{\raggedright\arraybackslash}p{\textwidth}@{}}
\toprule
\textbf{Algorithm 2: Single-KV-Cache Sparse/Dynamic-BCAS \& DualHybrid Gate} \\
\midrule
\textbf{Input:} LLM $\mathcal{M}$, frozen $(H_{\mathrm{diag}}, \Hbind)$, prompt $p_{1:L} = c \oplus x$, constants $(\tau_{\mathrm{trig}}=0.20, \tau_{\mathrm{target}}=0.02, \beta_{\max}=4.5, \tau_H, \tau_{\mathrm{b}})$. \\
\textbf{Output:} Faithful generated sequence $y_{1:T}$. \\
\textbf{1:} Prefill $p_{1:L-1}$ \emph{once} via 2,048-token chunked SDPA (\texttt{logits\_to\_keep=1}); store Single KV-Cache $(K,V)_{1:L-1}$. \\
\textbf{2:} Obtain zero-oracle partition $T(e_0) \sqcup C(e_0) \sqcup O(e_0)$. \emph{(Fixed-$\beta$ Sparse-BCAS skips Steps 3--9 and enters Step 10 strictly single-pass.)} \\
\textbf{3:} \textbf{Step-0 Probe ($q_{\text{len}}=1$):} Run unsteered decode on final prompt token $p_L$ reusing $(K,V)_{1:L-1}$; read first token $y_1^{\mathrm{dir}}$, entropy $H_0$, and $\SC_0 = \SC(H_{\mathrm{diag}})$ (Eq.~\ref{eq:sc}). \\
\textbf{4:} \textbf{if} $H_0 \le \tau_H$ (or $\SC_0 \le \tau_{\mathrm{trig}}$ in clean tracks) \textbf{then} \\
\textbf{5:} \quad Emit $y_1^{\mathrm{dir}}$ and continue standard unsteered decode (Pass-Through, zero extra forward). \\
\textbf{6:} \textbf{else} \\
\textbf{7:} \quad Crop only the 1 probe token from KV-Cache back to $(K,V)_{1:L-1}$ (prefill never recomputed). \\
\textbf{8:} \quad \textbf{if} $\SC_0 \le \tau_{\mathrm{b}}$ \textbf{then} set $\beta^*$ via Eq.~(\ref{eq:betastar}) and ternary $b(\beta^*)=\{+\beta^*, -\beta^*, 0\}$ on $(T,C,O)$. \\
\textbf{9:} \quad \textbf{else} engage Safety Brake: preserve $C(e_0)$ via Soft-BCAS or AttnRecovery (promoting top-mass passage in $C(e_0)$). \\
\textbf{10:} \quad \textbf{for} $t = 1, \dots, T$ ($q_{\text{len}}=1$, starting at $p_L$) \textbf{do} \\
\textbf{11:} \qquad \textbf{if} entity transition detected (Dynamic-BCAS) \textbf{then} update 1D mask $b(\beta^*)$ in place (KV-Cache untouched). \\
\textbf{12:} \qquad Run fused SDPA decode with $\ind[(\ell,h)\in\Hbind]\cdot b(\beta^*)$ (Eq.~\ref{eq:sdpa}); emit $y_t$ and append to KV-Cache. \\
\textbf{13:} \quad \textbf{end for} \\
\textbf{14:} \textbf{end if} \\
\bottomrule
\end{tabular}
\par\vspace{2pt}{\scriptsize\emph{Implementation variants:} Reported latency ($\le$4.1\%) and VRAM ($\le 0.4$\,MB up to 14.8B) correspond strictly to the main/32K Single-KV-Cache sparse-head path above. Two auxiliary tracks use task-adapted variants: multi-document QA gates via mid-layer mean attention calibrated on 50 examples and routes between target-passage and expanded-passage prompts (AttnRecovery), while free-form summarization applies a layer-range controller for online entity transitions.}
\end{minipage}

\begin{table}[ht!]
\centering
\scriptsize
\setlength{\tabcolsep}{4pt}
\renewcommand{\arraystretch}{1.04}
\resizebox{\textwidth}{!}{%
\begin{tabular}{lcccccc}
\toprule
\textbf{Method} & \textbf{Intra-Ctx ICBI} & \textbf{Sparse 1.4K$\to$32K} & \textbf{Single-KV} & \textbf{Closed-Form $\beta^*$} & \textbf{$O(L)$ 32K} & \textbf{RAG Brake} \\
\midrule
Lookback Lens \citep{chuang2024lookback} & $\times$ (Coarse) & $\times$ (Probe) & $\checkmark$ & $\times$ & $\checkmark$ & $\times$ \\
CAD \citep{shi2024trusting} & $\times$ (0/11 sig.) & $\times$ (Logit) & $\times$ (2-pass) & $\times$ & $\times$ & $\times$ \\
DoLa \citep{chuang2024dola} & $\times$ (7/7 drop) & $\times$ (Layer) & $\checkmark$ & $\times$ & $\checkmark$ & $\times$ \\
PASTA \citep{zhang2024pasta} & $\triangle$ (Non-tgt drop) & $\triangle$ (Val search) & $\triangle$ (Static) & $\times$ & $\times$ ($O(L^2)$) & $\times$ \\
SpotLight \citep{venkateswaran2025spotlight} & $\triangle$ (100\% heads) & $\times$ (Uniform) & $\triangle$ (Dynamic) & $\times$ & $\times$ ($O(L^2)$) & $\times$ \\
Self-Refine \citep{madaan2023selfrefine} & $\times$ (Regresses) & $\times$ (Prompt) & $\times$ ($+109\%$ tok) & $\times$ & $\times$ & $\times$ \\
\midrule
\rowcolor{hlbg}
\textbf{Sparse/Dynamic-BCAS + DualHybrid (Ours)} & \textbf{$\checkmark$ (13/13)} & \textbf{$\checkmark$ (Top-15\%)} & \textbf{$\checkmark$ (1-pass)} & \textbf{$\checkmark$ (229:1+13:0)} & \textbf{$\checkmark$ ($\le$0.4\,MB)} & \textbf{$\checkmark$ (21/21 + Wiki)} \\
\bottomrule
\end{tabular}}
\caption{\textbf{Structured comparison with contextual faithfulness and post-hoc attention steering methods.} $\checkmark$/$\triangle$/$\times$: full/partial/no support; $\beta^*$: steering strength; $O(L)$: linear memory in context length $L$; parenthetical stats summarize Section~\ref{sec:results}.}
\label{tab:related}
\end{table}

\vspace{8pt}
\section{Complete Per-Model Experimental Results and Supplementary Figures}
\label{app:tables}

This section reports full per-model results and supplementary diagnostic plots across all evaluated benchmarks.

\begin{figure}[ht!]
\centering
\includegraphics[width=\textwidth]{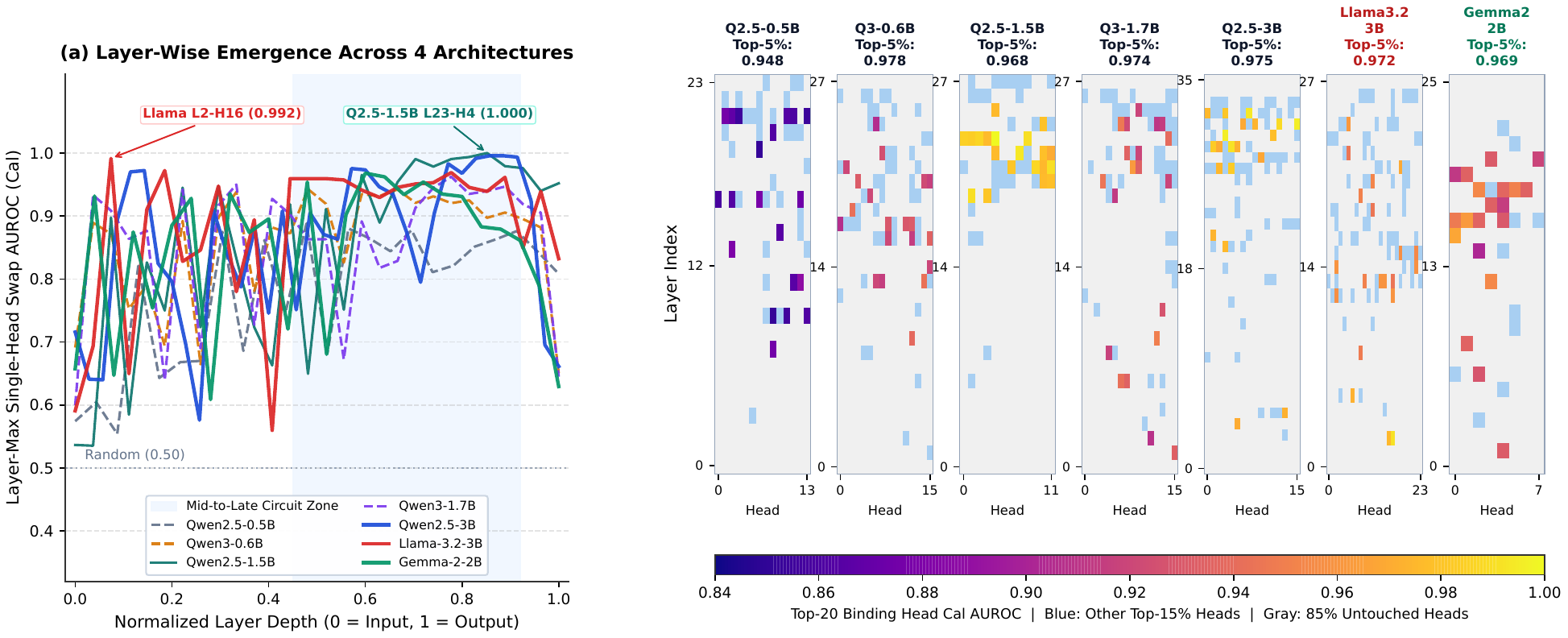}
\caption{\textbf{Per-(Layer, Head) Swap AUROC Heatmaps Across Architectures.} Binding attribution concentrates sharply in Top-5\%--15\% mid-to-deep heads while 85\% of heads remain neutral.}
\label{fig:supp_circuits}
\end{figure}

\begin{figure}[ht!]
\centering
\includegraphics[width=0.96\textwidth]{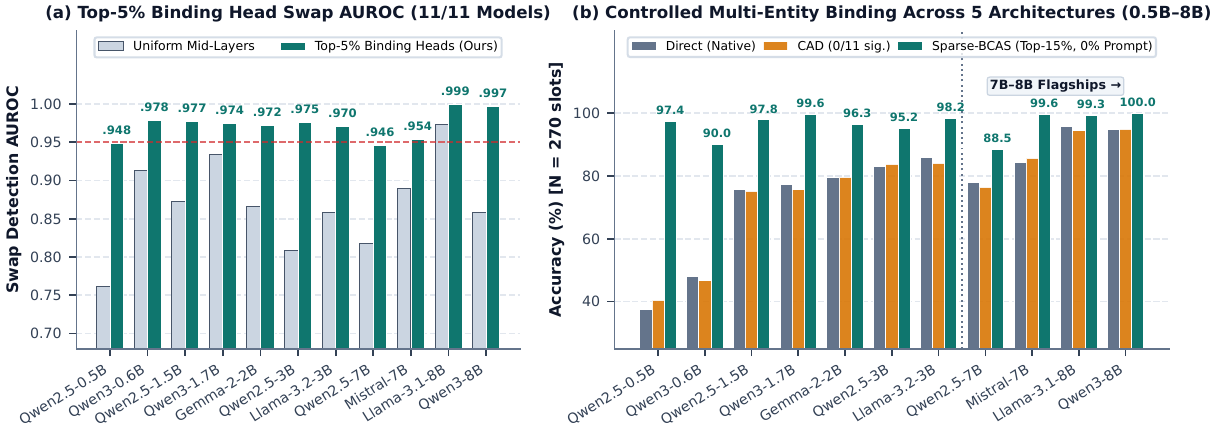}
\caption{\textbf{Controlled multi-entity binding across 11 models and 5 architectures ($N=270$).} Top-5\% swap AUROC (0.9461--0.9991) and accuracy gains of Sparse-BCAS vs.\ Direct, CAD, DoLa, SpotLight, and PASTA.}
\label{fig:supp_expA}
\end{figure}

\begin{figure}[ht!]
\centering
\includegraphics[width=0.96\textwidth]{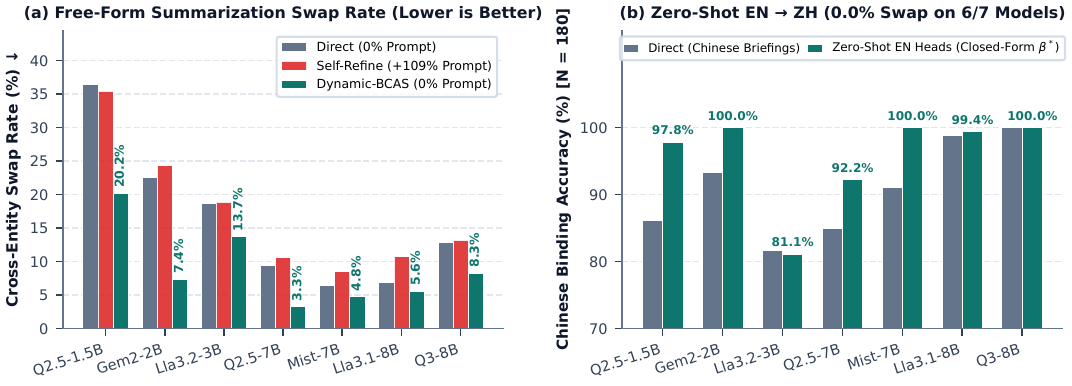}
\caption{\textbf{Free-form continuous summarization (540 facts) and zero-shot cross-lingual transfer (\texttt{EN}$\to$\texttt{ZH}, 180 slots).} Left: Dynamic-BCAS reduces swaps on 7/7 models while improving \texttt{uniq-4g} fluency at 0\% extra prompt tokens. Right: English-calibrated 1.4K heads eliminate Chinese swaps to 0.0\% on 6/7 models.}
\label{fig:supp_ff_zh}
\end{figure}

\begin{figure}[ht!]
\centering
\includegraphics[width=0.96\textwidth]{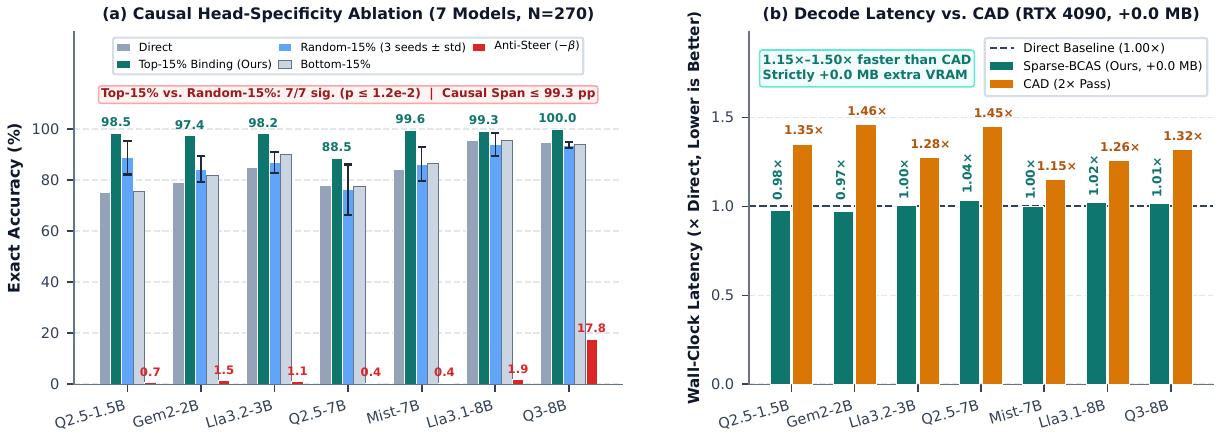}
\caption{\textbf{Causal Head-Specificity Ablation (Top-15\% vs.\ Random-15\% / Bottom-15\% / Anti-Steer $-\beta$) and Single-KV-Cache Relative Decode Latency vs.\ CAD on RTX~4090 (7 Models $\times$ 5 Architectures).}}
\label{fig:supp_causal}
\end{figure}

\begin{figure}[ht!]
\centering
\includegraphics[width=0.96\textwidth]{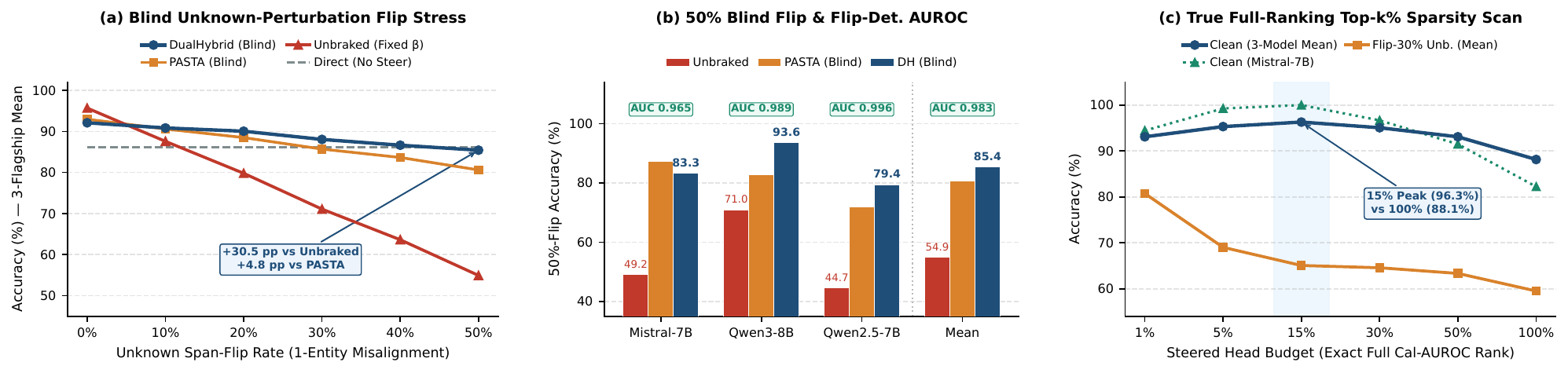}
\caption{\textbf{100\% blind unknown-perturbation alignment-flip stress (a--b) and true full-ranking head-sparsity scan (c) across three A100 flagships ($N=270$, zero perturbation-label access).} Clean and 1-entity-misaligned inputs invoke the identical blind decision function and fixed-$\beta$ steering branch (toggling only the clean-$D_{\mathrm{cal}}$ q95 $\SC_0$ brake). Blind $\SC_0$ detects flipped spans at 0.965--0.996 AUROC (mean 0.983; 5.1\% FPR / 90.0\% TPR), preserving 85.4\% accuracy at 50\% flip vs.\ 54.9\% Unbraked ($+30.5$\,pp) and 80.6\% blind PASTA ($+4.8$\,pp). Under exact full AUROC ranking (c), clean accuracy peaks at Top-15\% (96.3\% vs.\ 88.1\% at 100\%).}
\label{fig:a5a7}
\end{figure}

\begin{table}[ht!]
\centering
\scriptsize
\setlength{\tabcolsep}{3.5pt}
\resizebox{\textwidth}{!}{%
\begin{tabular}{lccccccccc}
\toprule
\textbf{Model} & \textbf{Direct} & \textbf{Top-5\%} & \textbf{Top-15\% (Ours)} & \textbf{Rand-15\% (3s)} & \textbf{Bot-15\%} & \textbf{Anti-Steer ($-\beta$)} & \textbf{McNemar vs Rand (s1)} & \textbf{$\Delta$VRAM} & \textbf{Latency (vs CAD)} \\
\midrule
\texttt{Qwen2.5-1.5B} & 75.2 & 98.5 & \textbf{98.5} & 88.8$\pm$6.6 & 75.6 & \textbf{0.74} (92.6) & $6.9\times 10^{-8}$  & +0.0\,MB & 0.979$\times$ (1.38$\times$ faster) \\
\texttt{Gemma-2-2B}   & 79.3 & 90.0 & \textbf{97.4} & 84.3$\pm$5.2 & 81.8 & \textbf{1.48} (73.0) & $4.9\times 10^{-4}$  & +0.0\,MB & 0.973$\times$ (1.50$\times$ faster) \\
\texttt{Llama-3.2-3B} & 85.2 & 95.2 & \textbf{98.2} & 86.8$\pm$4.1 & 90.0 & \textbf{1.11} (96.3) & $2.2\times 10^{-4}$  & +0.0\,MB & 1.004$\times$ (1.27$\times$ faster) \\
\texttt{Qwen2.5-7B}   & 77.8 & 87.0 & \textbf{88.5} & 76.2$\pm$9.9 & 77.4 & \textbf{0.37} (81.8) & $2.3\times 10^{-17}$ & +0.0\,MB & 1.036$\times$ (1.40$\times$ faster) \\
\texttt{Mistral-7B}   & 84.4 & 98.5 & \textbf{99.6} & 86.2$\pm$6.6 & 86.7 & \textbf{0.37} (94.8) & $8.7\times 10^{-19}$ & +0.0\,MB & 1.002$\times$ (1.15$\times$ faster) \\
\texttt{Llama-3.1-8B} & 95.6 & 87.4 & \textbf{99.3} & 94.0$\pm$4.5 & 95.6 & \textbf{1.85} (97.8) & $1.2\times 10^{-2}$  & +0.0\,MB & 1.022$\times$ (1.23$\times$ faster) \\
\texttt{Qwen3-8B}     & 94.8 & 100.0 & \textbf{100.0} & 93.6$\pm$1.2 & 94.1 & \textbf{17.78} (77.8) & $9.5\times 10^{-7}$ & +0.0\,MB & 1.014$\times$ (1.30$\times$ faster) \\
\bottomrule
\end{tabular}}
\caption{\textbf{Causal Head-Specificity Ablation and Hardware Latency/VRAM ($N=270$; \% and Anti-Steer induced swap in parentheses).} Top-15\% beats Random-15\% (3-seed mean$\pm$std; paired McNemar compares Top-15\% against Seed 1) on 7/7 models while Anti-Steer collapses accuracy to 0.37\%--17.78\% (up to 99.3\,pp causal span).}
\label{tab:app_causal}
\end{table}

\begin{table}[ht!]
\centering
\scriptsize
\setlength{\tabcolsep}{4pt}
\begin{tabular}{lcccccccc}
\toprule
\textbf{Model} & \textbf{Tier (Mean Tok)} & \textbf{Direct (Swap)} & \textbf{CAD} & \textbf{SpBCAS (Swap)} & \textbf{Log-$\beta$} & \textbf{Anti-Steer} & \textbf{Peak VRAM ($\Delta$)} & \textbf{Sec/Slot ($\times$Dir)} \\
\midrule
\texttt{Qwen2.5-7B} & 1.4K (1363) & 90.0 (7.8) & --- & \textbf{100.0} (0.0) & --- & --- & 15020\,MB (+0.0) & 0.27s (1.037$\times$) \\
\texttt{Qwen2.5-7B} & 4K (4078)   & 85.6 (10.0) & 84.4 & \textbf{100.0} (0.0) & --- & --- & 15366\,MB (+0.0) & 0.60s (1.034$\times$) \\
\texttt{Qwen2.5-7B} & 8K (7972)   & 82.2 (12.2) & 82.2 & \textbf{100.0} (0.0) & --- & --- & 15531\,MB (+0.1) & 1.17s (1.033$\times$) \\
\texttt{Qwen2.5-7B} & 16K (15888) & 75.6 (13.3) & 73.3 & \textbf{96.7} (1.1)  & \textbf{97.8} & --- & 15926\,MB (+0.1) & 2.58s (1.024$\times$) \\
\texttt{Qwen2.5-7B} & 32K (31645) & 74.4 (14.4) & ---  & \textbf{95.6} (1.1)  & \textbf{96.7} & \textbf{0.0} & 16945\,MB (+0.2) & 6.52s (1.034$\times$) \\
\midrule
\texttt{Mistral-7B} & 1.4K (1662) & 83.3 (14.4) & ---  & \textbf{100.0} (0.0) & --- & --- & 14233\,MB (+0.0) & 0.42s (1.175$\times$) \\
\texttt{Mistral-7B} & 4K (4117)   & 81.1 (14.4) & 80.0 & \textbf{100.0} (0.0) & --- & --- & 14586\,MB (+0.0) & 0.69s (1.071$\times$) \\
\texttt{Mistral-7B} & 8K (8089)   & 76.7 (20.0) & 77.8 & \textbf{100.0} (0.0) & --- & --- & 15144\,MB (+0.1) & 1.34s (1.059$\times$) \\
\texttt{Mistral-7B} & 16K (16117) & 70.0 (21.1) & 66.7 & \textbf{100.0} (0.0) & \textbf{100.0} & --- & 16346\,MB (+0.1) & 2.99s (1.028$\times$) \\
\texttt{Mistral-7B} & 32K (32116) & 58.9 (28.9) & ---  & \textbf{100.0} (0.0) & \textbf{100.0} & \textbf{0.0} & 18726\,MB (+0.2) & 7.70s (1.019$\times$) \\
\midrule
\texttt{Llama-3.1-8B} & 1.4K (1367) & 94.4 (4.4)  & ---  & \textbf{97.8} (1.1) & --- & --- & 15848\,MB (+0.0) & 0.26s (1.036$\times$) \\
\texttt{Llama-3.1-8B} & 4K (4080)   & 91.1 (3.3)  & 95.6 & \textbf{97.8} (2.2) & --- & --- & 16354\,MB (+0.0) & 0.61s (1.033$\times$) \\
\texttt{Llama-3.1-8B} & 8K (8004)   & 87.8 (7.8)  & 88.9 & \textbf{95.6} (2.2) & --- & --- & 16800\,MB (+0.0) & 1.23s (1.022$\times$) \\
\texttt{Llama-3.1-8B} & 16K (15894) & 88.9 (4.4)  & 86.7 & \textbf{96.7} (2.2) & 95.6 & --- & 17746\,MB (+0.1) & 2.81s (1.018$\times$) \\
\texttt{Llama-3.1-8B} & 32K (31656) & 76.7 (13.3) & ---  & \textbf{93.3} (2.2) & \textbf{97.8} & \textbf{0.0} & 19971\,MB (+0.1) & 7.33s (1.011$\times$) \\
\midrule
\texttt{Qwen3-8B} & 1.4K (1367) & 92.2 (6.7)  & ---  & \textbf{100.0} (0.0) & --- & --- & 16238\,MB (+0.1) & 0.35s (1.017$\times$) \\
\texttt{Qwen3-8B} & 4K (4082)   & 90.0 (8.9)  & 91.1 & \textbf{100.0} (0.0) & --- & --- & 16816\,MB (+0.0) & 0.70s (1.020$\times$) \\
\texttt{Qwen3-8B} & 8K (7976)   & 83.3 (15.6) & 80.0 & \textbf{100.0} (0.0) & --- & --- & 17321\,MB (+0.0) & 1.38s (1.024$\times$) \\
\texttt{Qwen3-8B} & 16K (15892) & 82.2 (14.4) & 86.7 & \textbf{100.0} (0.0) & \textbf{100.0} & --- & 18360\,MB (+0.1) & 3.17s (1.019$\times$) \\
\texttt{Qwen3-8B} & 32K (31649) & 73.3 (21.1) & ---  & \textbf{100.0} (0.0) & \textbf{100.0} & \textbf{0.0} & 20776\,MB (+0.1) & 8.28s (1.017$\times$) \\
\midrule
\rowcolor{subbg}
\texttt{Qwen2.5-14B} & 16K (15888) & 86.7 (13.3) & 86.7 & \textbf{100.0} (0.0) & \textbf{100.0} & --- & 31679\,MB (+4.0) & 9.35s (1.041$\times$) \\
\rowcolor{subbg}
\texttt{Qwen2.5-14B} & 32K (31645) & 80.0 (20.0) & ---  & \textbf{98.9} (1.1)  & \textbf{100.0} & \textbf{13.3} & 34938\,MB (+0.0) & 25.02s (1.035$\times$) \\
\rowcolor{subbg}
\texttt{Qwen3-14B}   & 16K (15892) & 87.8 (10.0) & 86.7 & \textbf{97.8} (0.0)  & \textbf{100.0} & --- & 31172\,MB (+0.0) & 8.62s (1.068$\times$) \\
\rowcolor{subbg}
\texttt{Qwen3-14B}   & 32K (31649) & 83.3 (12.2) & ---  & \textbf{97.8} (0.0)  & \textbf{100.0} & \textbf{56.7} & 33943\,MB (+0.4) & 21.97s (1.041$\times$) \\
\bottomrule
\end{tabular}
\caption{\textbf{Zero-shot 1.4K$\to$32K extrapolation across six 7B--14.8B models.} All models reuse 1.4K-calibrated Top-15\% heads with zero recalibration; both 14.8B models reach 100.0\% (0.0\% swap) at 32K under log-scaled $\beta$ ($p\le 6.1\times 10^{-5}$ vs.\ Direct) with $\le 0.4$\,MB extra peak VRAM.}
\label{tab:app_32k}
\end{table}

\begin{table}[ht!]
\centering
\scriptsize
\setlength{\tabcolsep}{4pt}
\resizebox{\textwidth}{!}{%
\begin{tabular}{lcccccccc}
\toprule
\textbf{Model} & \textbf{Top-20 IoU} & \textbf{Top-15\% IoU} & \textbf{3-Stage Depth (Ret $\to$ Shared $\to$ Bind)} & \textbf{Direct} & \textbf{Shared (H)} & \textbf{Ret-Only} & \textbf{Bind-Only} & \textbf{McNemar B:R ($p$)} \\
\midrule
\texttt{Qwen2.5-1.5B} & .176 & .282 & 49.2\% $\to$ 73.9\% $\to$ \textbf{86.4\%} & 75.2 & 97.0 (22) & 84.8 & \textbf{85.2} & 13:12 (n.s.) \\
\texttt{Gemma-2-2B}   & .333 & .476 & 47.3\% $\to$ 50.6\% $\to$ \textbf{69.5\%} & 80.0 & 97.8 (20) & 85.6 & \textbf{87.4} & 16:11 (n.s.) \\
\texttt{Llama-3.2-3B} & .212 & .464 & 43.8\% $\to$ 60.3\% $\to$ \textbf{72.5\%} & 84.8 & 96.7 (64) & 42.6 & \textbf{90.4} & \textbf{129:0} ($2.9\times 10^{-39}$) \\
\texttt{Qwen2.5-7B}   & .176 & .396 & 58.8\% $\to$ 69.7\% $\to$ \textbf{82.3\%} & 90.4 & 100.0 (67) & 93.0 & 88.5 & 1:13 ($1.8\times 10^{-3}$) \\
\texttt{Mistral-7B}   & .212 & .394 & 48.3\% $\to$ 60.1\% $\to$ \textbf{72.3\%} & 84.4 & 96.7 (87) & 78.1 & \textbf{88.1} & \textbf{33:6} ($1.4\times 10^{-5}$) \\
\texttt{Llama-3.1-8B} & .143 & .474 & 46.1\% $\to$ 52.9\% $\to$ \textbf{67.3\%} & 95.6 & 97.4 (99) & 78.9 & \textbf{95.2} & \textbf{50:6} ($1.0\times 10^{-9}$) \\
\texttt{Qwen3-8B}     & .212 & .357 & 43.9\% $\to$ 62.2\% $\to$ \textbf{79.5\%} & 94.8 & 100.0 (91) & 90.7 & \textbf{94.1} & \textbf{12:3} ($3.5\times 10^{-2}$) \\
\bottomrule
\end{tabular}}
\caption{\textbf{Dissection of Sparse Binding Heads vs.\ Retrieval Heads \citep{wu2025retrieval} across 7 models and 5 architectures.} Both \texttt{Top-20 IoU} (20 vs.\ 20 heads) and \texttt{Top-15\% IoU} compare equal-sized sets across all 7 models.}
\label{tab:app_wp2}
\end{table}

\begin{table}[ht!]
\centering
\scriptsize
\setlength{\tabcolsep}{4.6pt}
\begin{tabular}{lcccccc}
\toprule
\textbf{Model} & \textbf{Direct (Swap)} & \textbf{Grid-Searched Fixed-$\beta$} & \textbf{Closed-Form Adp-$\beta^*$ (Swap)} & \textbf{Trigger Rate} & \textbf{Mean $\beta^*$ (Trig.)} & \textbf{McNemar W:L ($p$)} \\
\midrule
\texttt{Qwen2.5-1.5B} & 75.2 (18.9) & 98.5 ($\beta$=4.0) & \textbf{97.8} (0.0)  & 80.7\%  & 1.61 (1.99) & \textbf{61:0} ($8.7\times 10^{-19}$) \\
\texttt{Gemma-2-2B}   & 79.3 (17.8) & 97.4 ($\beta$=3.0) & \textbf{97.8} (0.4)  & 96.7\%  & 1.84 (1.91) & \textbf{50:0} ($1.8\times 10^{-15}$) \\
\texttt{Llama-3.2-3B} & 84.8 (11.5) & 97.8 ($\beta$=4.0) & \textbf{96.7} (0.0)  & 100.0\% & 2.18 (2.18) & \textbf{32:0} ($4.7\times 10^{-10}$) \\
\texttt{Qwen2.5-7B}   & 77.8 (8.2)  & 88.5 ($\beta$=6.0) & \textbf{86.7} (1.1)  & 90.7\%  & 1.50 (1.65) & \textbf{24:0} ($1.2\times 10^{-7}$)  \\
\texttt{Mistral-7B}   & 84.4 (13.0) & 99.6 ($\beta$=6.0) & \textbf{98.9} (0.7)  & 99.3\%  & 2.05 (2.06) & \textbf{39:0} ($3.6\times 10^{-12}$) \\
\texttt{Llama-3.1-8B} & 95.6 (3.3)  & 99.3 ($\beta$=6.0) & \textbf{98.5} (0.0)  & 98.5\%  & 1.69 (1.72) & \textbf{9:1} ($2.1\times 10^{-2}$)   \\
\texttt{Qwen3-8B}     & 94.8 (4.8)  & 100.0 ($\beta$=2.0)& \textbf{100.0} (0.0) & 98.2\%  & 1.92 (1.96) & \textbf{14:0} ($1.2\times 10^{-4}$)  \\
\bottomrule
\end{tabular}
\caption{\textbf{Proposition~\ref{prop:tilting} closed-form adaptive $\beta_t^*$ across 7 models (1,890 slots; fixed global constants $\tau_{\mathrm{trig}}=0.20, \tau_{\mathrm{target}}=0.02, \beta_{\max}=4.5$).} Aggregate wins vs.\ regressions = 229:1 (standalone closed-form run; small-model \texttt{Direct} varies by 1--3/270 \texttt{bf16} slots vs.\ Table~\ref{tab:expA}'s unified baseline run).}
\label{tab:app_wp3}
\end{table}

\begin{table}[ht!]
\centering
\scriptsize
\setlength{\tabcolsep}{4pt}
\resizebox{\textwidth}{!}{%
\begin{tabular}{lccccc|cccc}
\toprule
 & \multicolumn{5}{c|}{\textbf{Agent JSON (210) \& Template-Free Prose (180)}} & \multicolumn{4}{c}{\textbf{Zero-Shot \texttt{EN}$\to$\texttt{ZH} (180 slots)}} \\
\textbf{Model} & \textbf{JSON Dir} & \textbf{CAD} & \textbf{JSON Ours} & \textbf{Prose Dir} & \textbf{Prose Ours} & \textbf{ZH Dir (Sw)} & \textbf{Adp-$\beta^*$ (Sw)} & \textbf{Mean $\beta^*$} & \textbf{W:L ($p$)} \\
\midrule
\texttt{Qwen2.5-1.5B} & 92.9 (5.7) & 93.3 & \textbf{100.0} (0.0) & 81.7 (16.7) & \textbf{98.3} (0.0) & 86.1 (12.8) & \textbf{97.8} (2.2) & 1.61 & 21:0 ($9.5\times 10^{-7}$) \\
\texttt{Gemma-2-2B}   & 91.0 (7.6) & 92.9 & \textbf{100.0} (0.0) & 84.4 (13.9) & \textbf{97.8} (0.0) & 93.3 (6.1)  & \textbf{100.0} (0.0)& 1.59 & 12:0 ($4.9\times 10^{-4}$) \\
\texttt{Llama-3.2-3B} & 97.1 (2.9) & 96.2 & \textbf{99.5} (0.0)  & 91.7 (7.8)  & \textbf{97.8} (0.0) & 81.7 (13.3) & 81.1 (0.0)          & 2.27 & 22:23 (n.s.) \\
\texttt{Qwen2.5-7B}   & 100.0 (0.0)& 100.0& \textbf{99.1} (0.0)  & 91.7 (7.2)  & \textbf{96.1} (0.0) & 85.0 (8.9)  & \textbf{92.2} (0.0) & 1.60 & 15:2 ($2.3\times 10^{-3}$) \\
\texttt{Mistral-7B}   & 100.0 (0.0)& 98.6 & \textbf{100.0} (0.0) & 90.6 (8.3)  & \textbf{95.6} (0.6) & 91.1 (8.3)  & \textbf{100.0} (0.0)& 2.24 & 16:0 ($3.1\times 10^{-5}$) \\
\texttt{Llama-3.1-8B} & 100.0 (0.0)& 96.2 & \textbf{100.0} (0.0) & 98.3 (1.1)  & \textbf{98.3} (0.0) & 98.9 (1.1)  & \textbf{99.4} (0.0) & 1.82 & 2:1 (n.s.) \\
\texttt{Qwen3-8B}     & 99.5 (0.5) & 98.1 & \textbf{100.0} (0.0) & 96.1 (2.2)  & \textbf{100.0} (0.0)& 100.0 (0.0) & \textbf{100.0} (0.0)& 1.84 & 0:0 (n.s.) \\
\bottomrule
\end{tabular}}
\caption{\textbf{Structured Agent JSON (210 slots), template-free prose (180 slots), and zero-shot \texttt{EN}$\to$\texttt{ZH} transfer (180 slots; swap rates in parentheses).}}
\label{tab:app_wp4}
\end{table}

\begin{table}[ht!]
\centering
\scriptsize
\setlength{\tabcolsep}{4pt}
\resizebox{\textwidth}{!}{%
\begin{tabular}{lcccccc}
\toprule
\textbf{Model} & \textbf{Direct Fact (Swap)} & \textbf{Self-Refine (Swap)} & \textbf{Online-Dyn-BCAS (Swap)} & \textbf{Adp-Dyn-BCAS (Swap)} & \textbf{uniq-4g Fluency} & \textbf{Extra Prompt Tok} \\
\midrule
\texttt{Qwen2.5-1.5B} & 60.7 (36.5) & 60.4 (35.4) & \textbf{76.8} (\textbf{20.2}) & 75.6 (20.4) & 0.924 $\to$ \textbf{0.930} & +109\% vs \textbf{0\%} \\
\texttt{Gemma-2-2B}   & 51.3 (22.6) & 48.5 (24.3) & 56.5 (\textbf{7.4})  & \textbf{56.7} (7.6)  & 0.810 $\to$ \textbf{0.831} & +109\% vs \textbf{0\%} \\
\texttt{Llama-3.2-3B} & 45.9 (18.7) & 44.6 (18.9) & 44.1 (13.9) & 44.1 (\textbf{13.7}) & 0.827 $\to$ 0.821 & +109\% vs \textbf{0\%} \\
\texttt{Qwen2.5-7B}   & 66.1 (9.4)  & 65.6 (10.6) & \textbf{66.3} (3.5)  & 65.9 (\textbf{3.3})  & 0.851 $\to$ \textbf{0.853} & +109\% vs \textbf{0\%} \\
\texttt{Mistral-7B}   & 77.2 (6.5)  & 68.2 (8.5)  & 74.1 (5.0)  & 75.6 (\textbf{4.8})  & 0.909 $\to$ \textbf{0.923} & +109\% vs \textbf{0\%} \\
\texttt{Llama-3.1-8B} & 73.2 (6.9)  & 68.5 (10.7) & 66.3 (\textbf{5.6})  & 65.9 (6.3)  & 0.802 $\to$ \textbf{0.825} & +109\% vs \textbf{0\%} \\
\texttt{Qwen3-8B}     & 61.5 (12.8) & 61.1 (13.2) & \textbf{67.0} (\textbf{8.3})  & \textbf{67.0} (8.9)  & 0.830 $\to$ \textbf{0.844} & +109\% vs \textbf{0\%} \\
\bottomrule
\end{tabular}}
\caption{\textbf{Free-form continuous three-paragraph summarization (60 documents, 540 facts).}}
\label{tab:app_expB}
\end{table}

\begin{figure}[ht!]
\centering
\includegraphics[width=0.62\textwidth]{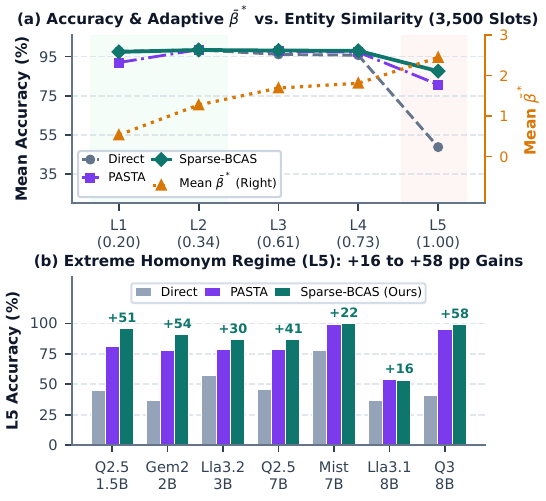}
\caption{\textbf{Five-level entity-similarity stress test (3,500 slots).} \textbf{(a)}~Native accuracy cliffs at L5 homonyms ($S_{\mathrm{lex}}=1.0$), while closed-form $\bar{\beta}^*$ stays near zero at L1--L2 (avoiding PASTA's $-42$\,pp drop) and ramps to $2.19$--$2.57$. \textbf{(b)}~At L5, Sparse-BCAS gains $+16$ to $+58$\,pp and beats PASTA on 6/7 models (up to $+15$\,pp).}
\label{fig:sim}
\end{figure}

\begin{table}[ht!]
\centering
\scriptsize
\setlength{\tabcolsep}{3.5pt}
\resizebox{\textwidth}{!}{%
\begin{tabular}{lcccccc}
\toprule
\textbf{Model} & \textbf{L1 ($S$=.195)} & \textbf{L2 ($S$=.344)} & \textbf{L3 ($S$=.608)} & \textbf{L4 ($S$=.726)} & \textbf{L5 Homonym ($S_{\mathrm{lex}}$=1.0)} & \textbf{L5 Oracle} \\
\midrule
\texttt{Qwen2.5-1.5B} & 99/99/\textbf{99} (0.00) & 99/99/\textbf{99} (0.58) & 94/100/\textbf{100} (1.39) & 94/100/\textbf{99} (1.62) & 45/81/\textbf{96} (2.47) & 96\% \\
\texttt{Gemma-2-2B}   & 99/100/\textbf{99} (0.01) & 98/100/\textbf{98} (0.94) & 99/100/\textbf{100} (1.33) & 98/99/\textbf{100} (1.33) & 37/78/\textbf{91} (2.57) & 91\% \\
\texttt{Llama-3.2-3B} & 100/58/\textbf{97} (1.64) & 100/99/\textbf{100} (1.90) & 95/95/\textbf{100} (2.09) & 95/93/\textbf{97} (2.19) & 57/79/\textbf{87} (2.49) & 86\% \\
\texttt{Qwen2.5-7B}   & 87/87/\textbf{87} (0.19) & 92/92/\textbf{92} (1.17) & 88/91/\textbf{89} (1.62) & 86/89/\textbf{90} (1.73) & 46/79/\textbf{87} (2.35) & 87\% \\
\texttt{Mistral-7B}   & 100/100/\textbf{100} (0.82) & 100/100/\textbf{100} (1.64) & 100/100/\textbf{100} (1.87) & 99/100/\textbf{100} (2.07) & 78/99/\textbf{100} (2.19) & 100\% \\
\texttt{Llama-3.1-8B} & 100/100/\textbf{100} (0.89) & 100/100/\textbf{100} (1.35) & 98/98/\textbf{98} (1.74) & 99/100/\textbf{100} (1.79) & 37/54/\textbf{53} (2.55) & 66\% \\
\texttt{Qwen3-8B}     & 100/100/\textbf{100} (0.20) & 100/100/\textbf{100} (1.36) & 99/100/\textbf{100} (1.82) & 99/100/\textbf{100} (1.96) & 41/95/\textbf{99} (2.53) & 100\% \\
\bottomrule
\end{tabular}}
\caption{\textbf{Five-level entity-similarity stress test ($7\times 500 = 3{,}500$ slots).} Cell format: \texttt{Direct / PASTA / \textbf{Sparse-BCAS} (mean closed-form $\bar{\beta}^*$)}.}
\label{tab:app_sim}
\end{table}

\begin{table}[ht!]
\centering
\scriptsize
\setlength{\tabcolsep}{3.4pt}
\resizebox{\textwidth}{!}{%
\begin{tabular}{lc|ccc|ccc}
\toprule
\multicolumn{8}{c}{\textbf{Part A: Boundary-Shift Sensitivity ($\pm$10 tok), Ternary Decomposition, and Exact Full-Ranking Top-$k\%$ ($N=270$)}} \\
\textbf{Model} & \textbf{$\pm$10 tok (Sp-BCAS)} & \textbf{$+\beta$ only} & \textbf{$-\beta$ only} & \textbf{$\pm\beta$ (Ours)} & \textbf{Top-5\%} & \textbf{Top-15\%} & \textbf{Top-100\%} \\
\midrule
\texttt{Qwen2.5-1.5B} & 97.4 / 97.8 & 91.1 & 92.2 & \textbf{97.8} & 98.5 & \textbf{97.8} & 97.8 \\
\texttt{Gemma-2-2B}   & 96.7 / 96.7 & 96.3 & \textbf{96.7} & 96.3 & 90.0 & \textbf{96.3} & 98.2 \\
\texttt{Llama-3.2-3B} & 97.8 / 98.2 & 96.7 & 95.9 & \textbf{98.2} & 95.2 & \textbf{98.2} & 98.5 \\
\texttt{Qwen2.5-7B}   & 87.8 / 87.8 & 88.5 & 83.3 & \textbf{88.5} & 87.0 & \textbf{88.5} & 78.9 \\
\texttt{Mistral-7B}   & 99.6 / 99.3 & 99.3 & 97.0 & \textbf{99.3} & 98.5 & \textbf{99.3} & 78.9 \\
\texttt{Llama-3.1-8B} & 99.6 / 98.9 & 99.3 & 98.5 & \textbf{99.3} & 87.4 & \textbf{99.3} & 96.7 \\
\texttt{Qwen3-8B}     & 100.0 / 100.0 & 99.6 & 99.6 & \textbf{100.0} & 100.0 & \textbf{100.0} & 100.0 \\
\bottomrule
\end{tabular}}
\vspace{4pt}
\resizebox{\textwidth}{!}{%
\begin{tabular}{l|cc|ccc|ccc|ccc}
\toprule
\multicolumn{12}{c}{\textbf{Part B: 100\% Blind Unknown-Perturbation Alignment-Flip Stress (A100-80GB, 5-Seed Mean, Zero Label Leakage)}} \\
& \textbf{FlipDet} & \textbf{Brake} & \multicolumn{3}{c|}{\textbf{0\% Clean (Unb / PASTA / DH)}} & \multicolumn{3}{c|}{\textbf{30\% Flip (Unb / PASTA / DH)}} & \multicolumn{3}{c}{\textbf{50\% Flip (Unb / PASTA / DH)}} \\
\textbf{Model (Direct)} & \textbf{AUROC} & \textbf{FPR / TPR} & \textbf{Unb} & \textbf{PASTA} & \textbf{DH-Blind} & \textbf{Unb} & \textbf{PASTA} & \textbf{DH-Blind} & \textbf{Unb} & \textbf{PASTA} & \textbf{DH-Blind} \\
\midrule
\texttt{Mistral-7B} (87.0) & .9646 & 3.0 / 78.5 & 98.2 & 94.1 & 96.3 & 68.8 & \textbf{89.3} & 89.0 & 49.2 & \textbf{87.3} & 83.3 \\
\texttt{Qwen3-8B} (94.8)   & .9888 & 3.3 / 91.8 & 100.0 & 99.6 & 98.5 & 82.3 & 89.7 & \textbf{95.7} & 71.0 & 82.7 & \textbf{93.6} \\
\texttt{Qwen2.5-7B} (76.7) & .9963 & 8.9 / 99.6 & 88.9 & 85.2 & 81.5 & 62.2 & 78.1 & \textbf{79.5} & 44.7 & 71.9 & \textbf{79.4} \\
\midrule
\rowcolor{hlbg}
\textbf{3-Flagship Mean} (86.2) & \textbf{.9832} & \textbf{5.1 / 90.0} & \textbf{95.7} & 93.0 & 92.1 & 71.1 & 85.7 & \textbf{88.1} & 54.9 & 80.6 & \textbf{85.4} \\
\bottomrule
\end{tabular}}
\caption{\textbf{Boundary-shift sensitivity, ternary decomposition, exact sparsity scan, and 100\% blind unknown-perturbation flip stress ($N=270$).} \textbf{Part~A:} \texttt{Top-5\%} reports exact full-ranking scores from Table~\ref{tab:app_causal}; ternary $\pm\beta$ equals or beats the stronger one-sided bias on 6/7 models (3 wins, 3 ties, 1 loss). On the three A100 flagships with full-ranking 1/5/15/30/50/100\% re-scans (Figure~\ref{fig:a5a7}c), Clean accuracies are \texttt{Mistral-7B} 94.4/99.3/\textbf{100.0}/96.7/91.5/82.2\%, \texttt{Qwen3-8B} 99.3/99.6/\textbf{100.0}/100/100/100\%, \texttt{Qwen2.5-7B} 85.6/87.0/\textbf{88.9}/88.5/87.8/82.2\%. \textbf{Part~B:} Clean and 1-entity-flipped inputs pass through the exact same blind decision function (never receiving \texttt{is\_flipped}) with identical fixed-$\beta$ unbraked branch and clean-$D_{\mathrm{cal}}$ q95 $\SC_0$ brake threshold (540-row per-example JSONLs archived). At 50\% flip, \texttt{DH-Blind} beats Unbraked on 3/3 models ($+30.5$\,pp, seed-0 McNemar $p\le 4.2\times 10^{-18}$) and beats blind PASTA on \texttt{Qwen3-8B} ($p=9.4\times 10^{-7}$) and \texttt{Qwen2.5-7B} ($p=7.0\times 10^{-5}$; \texttt{Mistral-7B} $p=0.20$ n.s.). Under strict normalized string equality (disallowing extra explanation), 50\%-flip macro accuracy is 78.2\% \texttt{DH-Blind} vs.\ 50.1\% Unbraked ($+28.1$\,pp) and 72.6\% PASTA ($+5.6$\,pp).}
\label{tab:app_a5a7}
\end{table}

\begin{table}[ht!]
\centering
\scriptsize
\setlength{\tabcolsep}{3.5pt}
\renewcommand{\arraystretch}{0.90}
\begin{tabular}{llccccc}
\toprule
\textbf{Dataset} & \textbf{Model} & \textbf{Direct} & \textbf{Random ($r=.04$--.08)} & \textbf{Lexical ($r=.39$--.76)} & \textbf{Dense MiniLM ($r=.31$--.42)} & \textbf{Oracle ($r\ge .95$)} \\
\midrule
HotpotQA & \texttt{Qwen2.5-1.5B} & 57.5 & .899 / 40.5$\to$61.5/\textbf{63.5} & .783 / 58.0$\to$62.5/\textbf{64.0} & \textbf{.729} / 47.5$\to$59.0/\textbf{61.5} & 72.0 / \textbf{65.5}/65.0 \\
HotpotQA & \texttt{Gemma-2-2B}   & 64.5 & .860 / 39.0$\to$\textbf{64.5}/63.5 & .832 / 66.0$\to$70.0/\textbf{71.0} & \textbf{.798} / 50.5$\to$64.0/\textbf{66.5} & 75.5 / 69.5/\textbf{70.5} \\
HotpotQA & \texttt{Llama-3.2-3B} & 66.0 & .907 / 28.5$\to$\textbf{60.0}/57.5 & .865 / 60.0$\to$67.0/\textbf{67.5} & \textbf{.828} / 45.5$\to$63.0/\textbf{66.5} & 73.0 / 69.5/\textbf{72.5} \\
HotpotQA & \texttt{Qwen2.5-7B}   & 69.5 & .905 / 37.5$\to$\textbf{63.5}/62.5 & .839 / 63.0$\to$\textbf{72.0}/71.5 & \textbf{.820} / 51.0$\to$65.5/\textbf{67.5} & 78.0 / 74.5/\textbf{74.5} \\
HotpotQA & \texttt{Mistral-7B}   & 62.5 & .806 / 33.0$\to$\textbf{55.0}/54.5 & .867 / 54.0$\to$59.0/\textbf{60.5} & \textbf{.800} / 39.5$\to$53.0/\textbf{55.0} & 67.0 / 63.5/\textbf{66.0} \\
HotpotQA & \texttt{Llama-3.1-8B} & 75.0 & .908 / 34.0$\to$\textbf{65.0}/62.5 & .909 / 69.0$\to$74.0/\textbf{78.5} & \textbf{.881} / 52.5$\to$69.5/\textbf{70.0} & 81.0 / 79.5/\textbf{80.0} \\
HotpotQA & \texttt{Qwen3-8B}     & 76.0 & .748 / 39.5$\to$\textbf{68.0}/64.0 & .779 / 70.0$\to$\textbf{74.5}/73.5 & \textbf{.763} / 55.5$\to$72.0/\textbf{72.0} & 81.0 / 77.0/\textbf{78.5} \\
\midrule
2Wiki & \texttt{Qwen2.5-1.5B} & 41.5 & .855 / 32.5$\to$40.5/\textbf{41.0} & .780 / 49.0$\to$46.5/\textbf{47.0} & \textbf{.789} / 34.0$\to$42.0/\textbf{42.0} & 50.0 / 43.0/\textbf{45.5} \\
2Wiki & \texttt{Gemma-2-2B}   & 41.0 & .941 / 22.5$\to$38.5/\textbf{39.5} & .855 / 48.0$\to$\textbf{51.0}/49.5 & \textbf{.850} / 35.5$\to$\textbf{43.5}/43.0 & 44.5 / \textbf{45.5}/44.5 \\
2Wiki & \texttt{Llama-3.2-3B} & 45.0 & .947 / 14.5$\to$\textbf{43.0}/40.0 & .838 / 44.5$\to$\textbf{49.0}/48.0 & \textbf{.868} / 30.0$\to$46.0/\textbf{48.5} & 45.5 / 49.0/\textbf{50.5} \\
2Wiki & \texttt{Qwen2.5-7B}   & 52.0 & .923 / 27.0$\to$46.5/\textbf{48.0} & .860 / 61.0$\to$59.0/\textbf{60.0} & \textbf{.865} / 40.5$\to$51.5/\textbf{53.0} & 61.0 / 53.5/\textbf{55.0} \\
2Wiki & \texttt{Mistral-7B}   & 43.5 & .878 / 16.5$\to$\textbf{35.5}/35.0 & .808 / 45.0$\to$45.0/\textbf{46.0} & \textbf{.867} / 30.0$\to$38.5/\textbf{39.0} & 44.5 / \textbf{46.0}/44.5 \\
2Wiki & \texttt{Llama-3.1-8B} & 54.5 & .958 / 18.0$\to$\textbf{41.0}/38.5 & .905 / 54.5$\to$56.0/\textbf{60.0} & \textbf{.931} / 39.5$\to$48.5/\textbf{48.5} & 63.0 / 56.5/\textbf{60.0} \\
2Wiki & \texttt{Qwen3-8B}     & 51.5 & .789 / 32.0$\to$45.0/\textbf{45.0} & .826 / 64.5$\to$56.5/\textbf{58.0} & \textbf{.822} / 47.5$\to$49.5/\textbf{51.5} & 66.5 / 53.5/\textbf{55.0} \\
\midrule
MuSiQue & \texttt{Qwen2.5-1.5B} & 31.0 & .639 / 11.5$\to$26.0/\textbf{27.0} & .766 / 28.0$\to$30.0/\textbf{32.5} & \textbf{.691} / 29.5$\to$31.5/\textbf{32.0} & 51.0 / 38.0/\textbf{38.5} \\
MuSiQue & \texttt{Gemma-2-2B}   & 36.0 & .632 / 12.5$\to$30.0/\textbf{32.5} & .786 / 31.0$\to$36.0/\textbf{38.5} & \textbf{.680} / 29.5$\to$35.5/\textbf{38.0} & 48.5 / 39.0/\textbf{41.5} \\
MuSiQue & \texttt{Llama-3.2-3B} & 33.0 & .605 / 4.5$\to$22.5/\textbf{23.5}  & .855 / 29.5$\to$36.0/\textbf{36.5} & \textbf{.733} / 25.5$\to$36.5/\textbf{37.0} & 49.0 / 40.0/\textbf{41.5} \\
MuSiQue & \texttt{Qwen2.5-7B}   & 37.0 & .594 / 10.5$\to$26.5/\textbf{28.0} & .849 / 34.0$\to$36.5/\textbf{43.5} & \textbf{.762} / 31.5$\to$39.5/\textbf{44.5} & 52.0 / 43.5/\textbf{49.5} \\
MuSiQue & \texttt{Mistral-7B}   & 35.0 & .598 / 5.5$\to$\textbf{27.5}/27.0  & .830 / 24.0$\to$33.5/\textbf{35.5} & \textbf{.809} / 18.0$\to$31.5/\textbf{35.5} & 44.0 / 38.0/\textbf{38.5} \\
MuSiQue & \texttt{Llama-3.1-8B} & 45.5 & .566 / 9.5$\to$30.0/\textbf{30.0}  & .886 / 32.0$\to$\textbf{49.5}/45.5 & \textbf{.833} / 27.5$\to$44.0/\textbf{44.5} & 52.5 / 50.0/\textbf{52.5} \\
MuSiQue & \texttt{Qwen3-8B}     & 37.5 & .585 / 10.5$\to$\textbf{25.0}/24.0 & .762 / 37.5$\to$\textbf{43.0}/42.0 & \textbf{.748} / 36.0$\to$\textbf{39.5}/38.0 & 53.5 / 46.0/\textbf{50.5} \\
\bottomrule
\end{tabular}
\caption{\textbf{Open-domain multi-document QA across four passage-locator tiers (21 model-dataset pairs, $N=200$ each).} Cell format: \texttt{Miss AUROC / Always-Rebind $\to$ DH-Soft / DH-AttnRec}. DualHybrid outperforms unbraked steering on all 21/21 dense \texttt{MiniLM} pairs.}
\label{tab:app_rag}
\end{table}

\begin{table}[ht!]
\centering
\scriptsize
\setlength{\tabcolsep}{2.4pt}
\renewcommand{\arraystretch}{1.04}
\resizebox{\textwidth}{!}{%
\begin{tabular}{l|ccc|ccc|cccc|cc}
\toprule
& \multicolumn{3}{c|}{\textbf{P2: Native Mean Abl.\ Multi / Single (\%)}} & \multicolumn{3}{c|}{\textbf{P3: Dedup.\ CF Shift / Bin-Flip / Strict (\%)}} & \multicolumn{4}{c|}{\textbf{M3: Same-Aligner (270, \%)}} & \multicolumn{2}{c}{\textbf{M4: 5-Split / Doc CI}} \\
\textbf{Model} & \textbf{Top-15} & \textbf{LM-Rand (3s)} & \textbf{True Bot-15} & \textbf{Top-15} & \textbf{LM-Rand (3s)} & \textbf{True Bot-15} & \textbf{Dir} & \textbf{HiLite} & \textbf{Tgt-1st} & \textbf{BCAS} & \textbf{IoU / AUROC} & \textbf{95\% Doc CI (pp)} \\
\midrule
\texttt{Mistral-7B} & \textbf{0.0} / 0.0 & 73.7 / 97.8 & 76.7 / 98.9 & \textbf{93.5 / 100.0 / 14.2} & 25.9 / 11.1 / 0.8 & 0.5 / 0.0 / 0.0 & 84.8 & 92.2 & 90.4 & \textbf{99.6} & .585 / .937$\pm$.007 & +14.81 [10.74, 19.26] \\
\texttt{Qwen3-8B}   & \textbf{0.0} / 0.0 & 67.4 / 89.6 & 92.2 / 100.0 & \textbf{94.8 / 100.0 / 94.2} & 44.0 / 38.9 / 36.1 & $-0.1$ / 0.0 / 0.0 & 94.8 & 97.0 & 98.9 & \textbf{100.0} & .509 / .983$\pm$.011 & +5.19 [2.59, 7.78] \\
\texttt{Qwen2.5-7B} & \textbf{18.9} / 22.2 & 65.2 / 81.5 & 63.3 / 86.7 & \textbf{93.2 / 100.0 / 64.2} & 52.1 / 56.4 / 32.4 & 0.5 / 0.0 / 0.0 & 76.7 & 81.5 & 85.9 & \textbf{88.9} & .599 / .924$\pm$.017 & +12.22 [8.89, 15.93] \\
\midrule
\rowcolor{subbg}
\texttt{Qwen2.5-14B} & --- & --- & --- & \textbf{89.9 / 100.0 / 75.0} & 40.0 / 23.9 / 17.8 & 1.8 / 0.0 / 0.0 & 98.5 & 99.6 & 99.3 & \textbf{100.0} & --- & +1.48 [0.00, 2.96] \\
\rowcolor{subbg}
\texttt{Qwen3-14B}   & --- & --- & --- & \textbf{58.3 / 76.7 / 75.8}  & 8.1 / 0.0 / 0.0    & 13.0 / 0.0 / 0.0 & 96.7 & 99.6 & 100.0 & \textbf{100.0} & --- & +3.33 [1.48, 5.56] \\
\midrule
\rowcolor{hlbg}
\textbf{Mean (3m / 5m)} & \textbf{6.3} / 7.4 & 68.8 / 89.6 & 77.4 / 95.2 & \textbf{86.0 / 95.3 / 64.7} & 34.0 / 26.1 / 17.4 & 3.1 / 0.0 / 0.0 & 90.3 & 94.0 & 94.9 & \textbf{97.7} & \textbf{.564 / .948} & \textbf{4/5 CI $>$ 0} \\
\bottomrule
\end{tabular}}
\caption{\textbf{Native multi/single-entity ablation, deduplicated counterfactual patching, same-aligner controls, and 5-split stability across five 7B--14.8B flagships (A100-80GB).} \textbf{P2} (3 flagships, $N=90$ paired slots/model; unablated Direct Multi/Single 83.3\%/96.3\%; single-entity isolates the target paragraph using gold answers with matched length 0.89--0.91) mean-ablates \texttt{o\_proj} head outputs with zero attention bias across Top-15\%, 3-seed layer-matched random (\texttt{LM-Rand (3s)}), and true lowest-cal-AUROC Bottom-15\% (\texttt{True Bot-15}), yielding 88.9\%/91.1\% non-degenerate omissions and 4.1\%/1.1\% degenerate outputs (Zero-Ablation Top-15\% means 4.1\%/3.7\% vs.\ 62.3\%/89.8\% \texttt{LM-Rand} and 79.3\%/93.0\% \texttt{True Bot-15}). \textbf{P3} evaluates the same 120 unique counterfactual pairs across 5 models (600 model--pair evaluations; full per-example JSONLs archived), reporting \emph{normalized logit-gap shift}, auxiliary first-step two-token \emph{logit-ordering reversal} $P(\Delta_{\mathrm{patched}}<0\mid\Delta_{\mathrm{clean}}>0)$ (pooled 572/600 = 95.3\%, 100\% on 4/5 models vs.\ 0/600 \texttt{True Bot-15}; shared-prefix caveat applies), and \emph{exact-answer flip after a step-zero intervention} (17/120 [\texttt{Mistral}'s 60 numeric items retain original answers], 113/120, 70/109, 90/120, 91/120; pooled 381/589 = 64.7\%, macro 64.7\% vs.\ \texttt{LM-Rand} pooled 303/1,767 = 17.1\%, macro 17.4\% and \texttt{True Bot-15} 0/589 = 0.0\%; 7B--8B 3-model mean 93.9/100.0/57.5\%). \textbf{M3} applies the identical Zero-Oracle aligner to Highlighting (7B--8B: 52:4, $p\le 7.8\times 10^{-3}$ on 3/3) and Target-First (46:10, sig.\ \texttt{Mistral-7B}); at 14.8B both Sparse-BCAS and \texttt{Qwen3-14B} Target-First reach 100.0\% (\texttt{Qwen2.5-14B} has 1/90 cal error with 142 heads tied at 1.0, broken deterministically by layer/head). \textbf{M4} reports 5-split stability and document-cluster 95\% CIs ($N=90$ docs, $B=1{,}000$). In additive steering (\textbf{M1}), Top-15\% significantly beats 3-seed layer-matched random on \texttt{Mistral-7B} (99.6\% vs.\ 92.1\%, 3/3 seeds), with small inconclusive gaps on \texttt{Qwen3-8B} (100.0\% vs.\ 99.6\%) and \texttt{Qwen2.5-7B} (88.9\% vs.\ 87.9\%).}
\label{tab:app_a100_causal}
\end{table}

\begin{table}[ht!]
\centering
\scriptsize
\setlength{\tabcolsep}{2.6pt}
\renewcommand{\arraystretch}{1.02}
\resizebox{\textwidth}{!}{%
\begin{tabular}{ll|c|cccccc|cc|cccccc}
\toprule
& & & \multicolumn{6}{c|}{\textbf{Zero-Oracle Lexical Multi-Hop Overall (\%)}} & \multicolumn{2}{c|}{\textbf{Hit / Miss (\%)}} & \multicolumn{6}{c}{\textbf{Oracle Gold-Passage Tier (\%)}} \\
\textbf{Dataset} & \textbf{Model} & \textbf{SC Miss} & \textbf{Direct} & \textbf{HiLite} & \textbf{Tgt-1st} & \textbf{Sp1.4K} & \textbf{Rebind} & \textbf{DH-Rec} & \textbf{DH Hit} & \textbf{DH / Reb Miss} & \textbf{Direct} & \textbf{HiLite} & \textbf{Tgt-1st} & \textbf{Sp1.4K} & \textbf{DH-Rec} & \textbf{Rebind} \\
\midrule
HotpotQA & \texttt{Mistral-7B} & .867 & 62.0 & 61.5 & \textbf{67.5} & 61.5 & 59.0 & 64.0 & 71.6 & 42.3 / 23.1 & 62.0 & 64.5 & 68.0 & 63.5 & 70.0 & \textbf{70.5} \\
HotpotQA & \texttt{Qwen3-8B}   & .782 & 76.0 & \textbf{77.0} & 73.0 & 71.5 & 70.0 & 75.0 & 83.1 & 51.9 / 28.8 & 76.0 & 77.5 & 79.0 & 78.0 & 80.0 & \textbf{82.5} \\
HotpotQA & \texttt{Qwen2.5-7B} & .839 & 72.0 & 73.5 & 72.0 & 70.0 & 66.0 & \textbf{76.0} & 79.7 & 65.4 / 26.9 & 72.0 & 75.5 & 73.5 & 74.0 & 78.0 & \textbf{80.5} \\
\midrule
2Wiki    & \texttt{Mistral-7B} & .808 & 42.5 & \textbf{49.5} & 44.0 & 40.0 & 48.0 & 49.0 & 49.3 & 47.9 / 29.2 & 42.5 & 49.0 & 48.0 & 43.0 & 50.5 & \textbf{56.5} \\
2Wiki    & \texttt{Qwen3-8B}   & .823 & 52.0 & 52.5 & 55.5 & 50.5 & \textbf{65.5} & 57.5 & 59.9 & 50.0 / 52.1 & 52.0 & 52.5 & 60.0 & 53.0 & 59.0 & \textbf{72.0} \\
2Wiki    & \texttt{Qwen2.5-7B} & .862 & 50.5 & 53.0 & 53.0 & 51.5 & \textbf{56.5} & \textbf{56.5} & 57.9 & 52.1 / 45.8 & 50.5 & 52.0 & 52.0 & 53.0 & 55.5 & \textbf{67.5} \\
\midrule
\rowcolor{hlbg}
\multicolumn{2}{l|}{\textbf{Macro (400 Qs; 1,200 evals)}} & \textbf{.830} & 59.2 & 61.2 & 60.8 & 57.5 & 60.8 & \textbf{63.0} & \textbf{66.9} & \textbf{51.6} / 34.3 & 59.2 & 61.8 & 63.4 & 60.8 & 65.5 & \textbf{71.6} \\
\bottomrule
\end{tabular}}
\caption{\textbf{Real natural Wikipedia multi-document QA same-aligner controls on 400 unique questions (200 HotpotQA + 200 2Wiki $\times$ 3 flagships = 1,200 model--question evaluations/tier; 2,400 logged predictions archived).} Every method receives the identical retrieved passages $T(e)$ (Lexical hit 74.0\% HotpotQA, 76.0\% 2Wiki; Oracle 100\%). Question-level two-sided paired sign-flip tests over the 400 unique questions (stratified bootstrap 95\% CIs): under imperfect Lexical retrieval, DualHybrid-AttnRecovery (\texttt{DH-Rec}, 63.0\%, vs.\ unconditional 1-passage expansion 62.0\%) beats Direct ($+3.83$\,pp, $p=0.00011$, 95\% CI $[+1.92,+5.75]$\,pp; pooled McNemar 88:42), while mean advantages over Highlight ($+1.83$\,pp, $p=0.117$), Target-First ($+2.17$\,pp, $p=0.055$), and Always-Rebind ($+2.17$\,pp, $p=0.101$) are inconclusive at the question level; on misses \texttt{DH-Rec} recovers $+17.3$\,pp over Rebind (51.6\% vs.\ 34.3\%). Static 1.4K \texttt{Sp1.4K} alone scores 57.5\% ($-1.7$\,pp vs.\ Direct), attributing lexical gains to DualHybrid routing. When gold evidence is known (Oracle), using gold passages directly (\texttt{Rebind}, 71.6\%, unconditional expansion 66.6\%) strictly outperforms \texttt{DH-Rec} (65.5\%, $-6.08$\,pp, $p<10^{-4}$), while \texttt{DH-Rec} still beats Direct ($+6.33$\,pp, $p<10^{-4}$) and Highlight ($+3.67$\,pp, $p=0.00076$; Target-First $+2.08$\,pp, $p=0.082$).}
\label{tab:app_real_wiki}
\end{table}

\clearpage
\section{Qualitative Case Studies}
\label{app:cases}

Table~\ref{tab:app_cases} illustrates four representative decoding contrasts drawn from our evaluation tracks: (1)~a 32K long-context unit swap where Direct and CAD copy competitor \texttt{42.1 TB/s} while Sparse-BCAS recovers \texttt{63.5 GB/s}; (2)~an L1 unrelated-entity sample where PASTA's global non-target suppression corrupts instruction following on \texttt{Llama-3.2-3B} while our zero-perturbation gate ($\beta_t^*=0$) preserves exact accuracy; (3)~an L5 extreme homonym conflict resolved automatically by $\beta_t^*\approx 2.5$; and (4)~a dense-RAG miss where Always-Rebind destroys self-rescue while DualHybrid brakes on high $\SC_0$ and recovers the true bridge entity via AttnRecovery.

\begin{table}[ht!]
\centering
\scriptsize
\setlength{\tabcolsep}{4pt}
\begin{tabular}{>{\raggedright\arraybackslash}p{0.14\textwidth}>{\raggedright\arraybackslash}p{0.26\textwidth}>{\raggedright\arraybackslash}p{0.26\textwidth}>{\raggedright\arraybackslash}p{0.265\textwidth}}
\toprule
\textbf{Scenario} & \textbf{Prompt / Span Setup} & \textbf{Baseline Failure} & \textbf{Ours (Sparse-BCAS / DualHybrid)} \\
\midrule
\textbf{32K Haystack} (\texttt{Mistral-7B}) & Target $T$: \texttt{Helios Grid: 63.5 GB/s}; Comp.\ $C$: \texttt{Vanguard Cloud: 42.1 TB/s} (32K dist.). & Direct (CAD at 16K): \texttt{42.1 TB/s} ($\SC_0=0.78$, cross-entity swap). & Sparse-BCAS ($\beta^*=2.56$): \texttt{63.5 GB/s} ($\SCtilde=0.02$, exact match, 0\% swap). \\
\textbf{L1 Low Sim.} (\texttt{Llama-3.2-3B}) & Target $T$ \& Comp.\ $C$ from disjoint domains ($S=0.195$). & PASTA: Suppresses query tokens in $O$, dropping L1 from 100\%$\to$58\%. & Adp-$\beta^*$: $\SC_0 \le 0.20 \Rightarrow \beta^*=0$ (Pass-Through), zero regression. \\
\textbf{L5 Homonym} (\texttt{Qwen3-8B}) & Two homonym entities ($S_{\mathrm{lex}}=1.0$) with distinct dates/metrics. & Direct: 41\% acc.; PASTA: 95\%. & Adp-$\beta^*$ ($\bar{\beta}^*=2.53$): \textbf{99\%} acc., compared with 100\% for Oracle. \\
\textbf{Noisy Dense RAG} (\texttt{Llama-3.1-8B}) & 2Wiki multi-hop; \texttt{MiniLM} misses hop-2 passage ($R=0$, gold in $C$). & Always-Rebind: Hard-cuts $C$, destroying self-rescue (54.5\%$\to$39.5\%). & DualHybrid: High $H_t \land \SC_0$ triggers Safety Brake + AttnRecovery, restoring exact answer. \\
\bottomrule
\end{tabular}
\caption{\textbf{Illustrative contrasts across four evaluation settings.}}
\label{tab:app_cases}
\end{table}

\section{Implementation Details and Reproducibility}
\label{app:repro}

\begin{itemize}[leftmargin=1.1em,itemsep=1.5pt,topsep=2pt]
    \item \textbf{Hardware \& Software:} Main, 32K, and RAG experiments on 0.5B--8B models ran on dual NVIDIA RTX~4090 (24\,GB) GPUs; the native ablation, counterfactual patching, 14.8B scale-up + 32K extrapolation, real-Wikipedia same-aligner controls, and 5-split stability suites (Tables~\ref{tab:app_32k}, \ref{tab:app_a100_causal}, and~\ref{tab:app_real_wiki}) ran on an NVIDIA A100 (80\,GB) GPU under PyTorch 2.5--2.10 with native fused SDPA and HuggingFace \texttt{transformers 4.57.6} in \texttt{bfloat16} with deterministic greedy decoding (\texttt{do\_sample=False}).
    \item \textbf{Memory-Safe 32K Execution:} Prefill processes contexts in 2,048-token chunks with \texttt{logits\_to\_keep=1}; decode hooks intercept solely $q_{\text{len}}=1$ attention calls on layers containing $\Hbind$, leaving all 85\% non-binding heads and stored KV tensors unaltered.
    \item \textbf{Constants, Track Variants \& Zero Leakage:} Calibration uses 30 disjoint 1.4K English documents ($D_{\mathrm{cal}}$, 90 slots, fixed seed). Closed-form adaptive tracks (Tables~\ref{tab:expA}, \ref{tab:app_wp3}, \ref{tab:app_sim}, and \texttt{EN}$\to$\texttt{ZH}) fix $\tau_{\mathrm{trig}}=0.20$, $\tau_{\mathrm{target}}=0.02$, and $\beta_{\max}=4.5$; fixed-$\beta$ main/32K tracks use calibration-selected $\beta$; multi-document QA uses 50-example mid-layer thresholds and AttnRecovery routing; and free-form summarization uses a layer-range controller.
    \item \textbf{Statistical Verification:} AUROC 95\% CIs use 1,000 stratified bootstrap resamples; paired accuracy tests use exact two-sided McNemar tests \citep{mcnemar1947note}, question-level paired sign-flip tests (Table~\ref{tab:app_real_wiki}), and document-level cluster bootstrap 95\% CIs ($N=90$ docs, $B=1{,}000$; Table~\ref{tab:app_a100_causal}).
\end{itemize}